%% file: main.tex
\documentclass[10pt,twocolumn,letterpaper]{article}

\usepackage{algorithm}
\usepackage{algpseudocode}
\usepackage[pagenumbers]{cvpr} % To force page numbers, e.g. for an arXiv version

\input{preamble}

\definecolor{cvprblue}{rgb}{0.21,0.49,0.74}
\usepackage[pagebackref,breaklinks,colorlinks,allcolors=cvprblue]{hyperref}

\def\confName{CVPR}
\def\confYear{2027}

\title{ViewLA: Recovering Frozen VLA Performance through Active Camera Control}

\author{%
  Woojin Jang\textsuperscript{1,*}\quad Seojin Ji\textsuperscript{1,*}\quad Junseo Park\textsuperscript{2}\quad Seungchan Kim\textsuperscript{3,\(\dagger\)}\quad Hyung-Sin Kim\textsuperscript{1,\(\dagger\)}\\[3pt]
  {\normalsize \textsuperscript{1}Seoul National University\quad \textsuperscript{2}Hongik University\quad \textsuperscript{3}Carnegie Mellon University}\\[3pt]
  {\small \textsuperscript{1}\texttt{\{\href{mailto:jinny9650@snu.ac.kr}{jinny9650}, \href{mailto:seojinji23@snu.ac.kr}{seojinji23}, \href{mailto:hyungkim@snu.ac.kr}{hyungkim}\}@snu.ac.kr}\quad \textsuperscript{2}\texttt{\href{mailto:jsphilip54@gmail.com}{jsphilip54@gmail.com}}\quad \textsuperscript{3}\texttt{\href{mailto:seungch2@andrew.cmu.edu}{seungch2@andrew.cmu.edu}}}\\[3pt]
  {\small \textsuperscript{*}Equal contribution.\qquad \textsuperscript{\(\dagger\)}Corresponding authors.}%
}

\begin{document}
 \maketitle
% \raggedbottom
 \input{sec/0_abstract}

 \input{sec/1_intro_new}
 \input{sec/2_related_work}
 \input{sec/3_preliminary}

 \input{sec/4_method}

 \input{sec/5_experiments}

 \input{sec/6_conclusion}

 {
     \small
     \bibliographystyle{ieeenat_fullname}
     \bibliography{references}
 }

\input{sec/X_suppl}

\end{document}

%% file: preamble.tex
\usepackage[T1]{fontenc}
\usepackage{tabularx}
\usepackage{multirow}
\usepackage{tikz}
\usepackage{booktabs,multirow,graphicx}
\usetikzlibrary{arrows.meta,positioning,calc}

\newcommand{\pihalf}{\ensuremath{\pi_{0.5}}\xspace}
\definecolor{draftgray}{rgb}{0.32,0.36,0.40}
\usepackage{pifont}

\newcommand{\ours}{\textup{\textsc{ViewLA}}\xspace}

\newcommand{\cmark}{\ding{51}} % 체크
\newcommand{\xmark}{\ding{55}} % 엑스

\newif\ifshowoptionalassets
\showoptionalassetsfalse

\usepackage{cuted}

%% file: sec/0_abstract.tex
\begin{abstract}
Vision-language-action (VLA) policies can fail familiar manipulation tasks when camera orientation or focal length changes. We propose \ours, a camera control framework that recovers task performance by aligning observations with the training camera geometry while keeping the VLA policy frozen. Assuming known training camera parameters and a fixed camera center, \ours uses the robot as a geometric reference. A lightweight prediction module reuses frozen VLA features to estimate image keypoint locations and a focal length correction factor, while proprioception provides the corresponding 3D keypoint positions. These measurements guide pan, tilt, and zoom control through PreAlign before manipulation and ChunkAlign during execution. Experiments with VLA policies across LIBERO suites show the highest average success for each policy under combined rotation and focal length perturbations, reaching 92.6--96.2\% compared with 21.7--88.1\% without correction. Through physical recapture, \ours also recovers task performance when both the gripper and target object are initially outside the external camera's field of view. These results show that active camera control can improve the robustness of frozen VLA policies.
\end{abstract}

%% file: sec/1_intro_new.tex
\section{Introduction}

\begin{figure*}[t]
    \centering
    \includegraphics[width=0.95\linewidth]{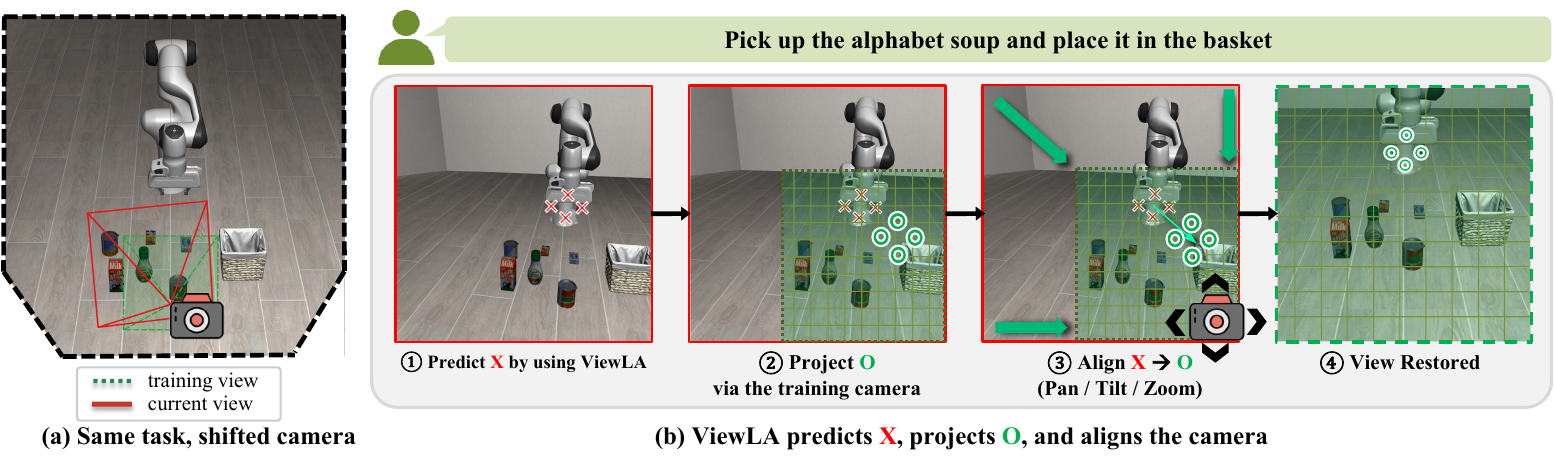}
    \vspace{-0.35cm}
    \caption{
    \textbf{Conceptual overview of \ours} 
    (a) Training (green) and deployment (red) views of the same workspace. 
    (b) \ours predicts image keypoints ($\times$) from frozen VLA features and computes reference projections ($\circ$) using proprioception and training camera parameter. These correspondences guide pan, tilt, and zoom control to reacquire an aligned observation for the frozen policy.
    }
    \vspace{-2ex}
    \label{fig:overview}
\end{figure*}

% Before releasing an arrow, an archer establishes a consistent anchor position for aiming [ ]. 
% %
% Likewise, we ask whether a robot can \textbf{prepare its view} before executing a learned manipulation skill.

A robot's ability to execute a learned manipulation skill depends on its workspace view. For vision-language-action (VLA) policies~\cite{brohan2023rt2,ghosh2024octo,kim2024openvla,black2025pi0,bjorck2025gr00t,kim2025oft,black2025pi05,zheng2025xvla}, camera orientation and focal length determine the image positions, scales, and visibility of the gripper and task objects. Remounting an external camera or replacing its lens can change these conditions after deployment. A policy can fail a familiar task even when the instruction and workspace remain unchanged~\cite{fei2025liberoplus,li2026generalizable}. These failures motivate recovering observation conditions that support successful execution of learned skills.

Prior work addresses camera mismatch by adapting visual representations~\cite{li2026generalizable}, synthesizing reference views using camera parameters~\cite{heo2026anycamvla}, or learning camera and manipulation behaviors together~\cite{liu2026sapave}. 
Adaptation requires \textit{additional training}, while view synthesis must \textit{infer} content absent from captured images. An actuated camera can instead observe unseen regions directly. We therefore ask: \emph{can we use the visual features of a frozen VLA to guide an actuated camera toward a view that restores task performance?}

% We therefore ask: \emph{can the visual features of a frozen VLA guide camera control to recover task performance after camera changes?}

% In this work, we ask how a frozen manipulation policy can guide an actuated camera back to a usable view. Camera motion can bring previously unseen regions into the image. However, the initial shift can place the gripper itself outside the frame, leaving the robot without the landmarks it needs to estimate a correction.

To this end, we introduce \textbf{\ours}, which uses the robot as a geometric reference for camera control (Fig.~\ref{fig:overview}). Lightweight prediction modules trained on the frozen VLA's external image features estimate a focal length ratio and the image locations of four end effector keypoints. Forward kinematics gives their 3D positions, and the training camera parameters determine where they should appear at the current robot pose. Building on robot keypoint calibration~\cite{lee2020dream} and visual servoing~\cite{chaumette2006visual}, the controller estimates the pan and tilt error from the correspondences between the predicted and reference locations, sets zoom from the predicted ratio, and captures a new observation. Only the prediction modules are trained; the policy stays frozen.

At deployment, if the gripper starts outside the frame and the first observation does not support a valid geometric fit, \ours{} briefly looks around the scene with the camera until it obtains a usable observation. Starting from a usable observation, \textbf{PreAlign} iteratively corrects the camera and recaptures the scene. 
% During manipulation, each action chunk moves the robot, providing a new observation of the end effector keypoints. 
During manipulation, each action chunk moves the robot, and which end effector keypoints are clearly visible changes with the gripper pose. \textbf{ChunkAlign} reuses the visual features computed for the current action chunk to progressively refine residual pan and tilt errors and update the view for the next chunk. The camera remains fixed after convergence.
% to predict the current action chunk and applies accepted pan–tilt corrections to the view used for the next chunk. 
% %
% The camera holds its setting after convergence.

We evaluate \ours{} in simulation across four LIBERO suites~\cite{liu2023libero} with three frozen policies. Averaged over the tested orientation and focal-length perturbations, \ours{} achieves 95.3\% success for OpenVLA-OFT~\cite{kim2025oft}, 96.2\% for \pihalf~\cite{black2025pi05}, and 92.6\% for X-VLA~\cite{zheng2025xvla}, the highest average for each policy among the evaluated baselines. Under the largest combined perturbation, X-VLA achieves 91.2\% success with \ours{}, compared with 53.8\% for AnyCamVLA supplied with ground-truth test-camera parameters (Tab.~\ref{tab:main_results}).
%
% On LIBERO-Object, when both the gripper and target begin outside the external image, \ours{} achieves at least 92\% success with each of the three policies (Tab.~\ref{tab:exp4_visibility}).
% On LIBERO-Object, all three policies achieve at least 92\% success with \ours{} even when both the gripper and object initially lie outside the external image (Tab.~\ref{tab:exp4_visibility}). 

% View synthesis methods such as AnyCamVLA cannot restore content absent from the captured images, which remains missing or blurred in the synthesized view even with ground-truth camera parameters 
View synthesis (e.g., AnyCamVLA) reconstructs a reference view from available images and learned priors, whereas camera control can \textit{directly recapture} the content. While their relative effectiveness may depend on the available visual evidence, X-VLA achieves 92\% success with \ours, compared with 35.8\% for AnyCamVLA, on LIBERO-Object even when both the gripper and object initially lie outside the external image (Tab.~\ref{tab:exp4_visibility}).

Our contributions are threefold:
\begin{itemize}[leftmargin=*]
    % \item \textbf{Camera recovery from frozen policy features.} 
    % %
     % We introduce \ours{}, which combines keypoint measurements from frozen VLA features with robot geometry to guide camera correction and reacquisition.

    % \item \textbf{Alignment before and during manipulation.} 
    % %
    % We develop PreAlign and ChunkAlign to recover an initial view and refine residual misalignment during execution.
    
    % \item \textbf{Alignment before and during manipulation.} 
    \item \textbf{Camera alignment from frozen policy features.} 
    We introduce \ours{}, which uses frozen VLA features with robot geometry to reacquire camera view in two stages:
    \begin{itemize}[label=$\circ$, nosep]
        \item \textbf{PreAlign}: initial view recovery before manipulation.
        \item \textbf{ChunkAlign}: residual misalignment refinement during execution.
    \end{itemize}
    
    \item \textbf{Robustness under camera perturbations.}
    Across frozen VLAs and LIBERO suites, our gains over baselines increase with perturbation severity.
    
    \item \textbf{Reacquisition of missing scene content.}
    We demonstrate that \ours{} outperforms view synthesis in task success under initial visibility loss, as it physically recapturing content absent from the input images.

\end{itemize}

%% file: sec/2_related_work.tex
\section{Related Work}
\label{sec:related}

\subsection{Vision-Language-Action Models}
VLA models generate robot actions based on visual observations and language instructions. RT-2~\cite{brohan2023rt2} transfers knowledge from vision and language pretraining to robot control, while OpenVLA~\cite{kim2024openvla} provides an open source model for generalist manipulation. $\pi_0$~\cite{black2025pi0} combines a pretrained vision language model with flow matching for continuous action generation. However, high success rates on LIBERO~\cite{liu2023libero}, one of the standard benchmarks for VLA evaluation, do not guarantee robustness to changes in observation conditions. LIBERO-Plus~\cite{fei2025liberoplus} evaluates VLAs under controlled perturbations, showing that even small viewpoint shifts can substantially degrade task performance.

% LIBERO-Plus~\cite{fei2025liberoplus} evaluates VLA robustness under controlled changes to camera viewpoints, object layouts, robot initial states, language instructions, lighting, background textures, and sensor noise. 
% Its results show that even VLA models with strong performance under the original camera setup can suffer substantial performance drops from small viewpoint shifts, which may limit their reliability in real-world deployment.

\subsection{Active Perception and Camera Adaptation}
There are several ways to address camera variation in a VLA pipeline: visual adaptation, action representations, and observation transformation. Li et al.~\cite{li2026generalizable} propose lightweight adaptation methods that either modulate visual tokens or apply low-rank updates to the visual encoder. 
% , using a few demonstrations from the new observation condition.
% Doc comment: CamVLA is not a baseline in our experiments; keep or drop.
CamVLA~\cite{li2026camvla} predicts actions in the camera frame and estimates the transformation from the camera to the robot base. AnyCamVLA~\cite{heo2026anycamvla} synthesizes images using the training and test camera parameters, then feeds them to a frozen policy. VistaBot~\cite{gu2026vistabot} combines geometric models with video diffusion to synthesize training-view observations without test-time camera calibration. 
% Active perception instead controls how observations are selected and acquired.

A complementary approach is active perception, which changes what the robot observes by selecting or acquiring views. ActiveVLA~\cite{liu2026activevla} selects virtual viewpoints and magnifies relevant regions in a 3D representation. LIME~\cite{sun2026lime} predicts camera motion conditioned on language describing a perception goal. SaPaVe~\cite{liu2026sapave} jointly learns camera control and manipulation. Mobi-$\pi$~\cite{yang2025mobipi} uses 3D Gaussian Splatting to evaluate candidate robot base poses for an existing manipulation policy. ObAct~\cite{wang2026obact} moves an observer arm to a better viewpoint found in a 3D Gaussian Splatting model built at test time. We study camera recovery for a frozen manipulation policy. \ours physically adjusts the external camera to recover the training camera geometry and reacquires scene content outside the initial image.

% Like AnyCamVLA, \ours aims to restore the training camera view. It does so by moving the physical camera and recapturing the scene. To correct the camera viewpoint, \ours combines cues from the frozen VLA's visual features with geometric information derived from proprioception.
% This physical recapture also allows scene regions outside the initial image.

\subsection{Camera Geometry and Alignment}
Robot keypoints provide geometric correspondences for camera pose estimation. DREAM~\cite{lee2020dream} detects robot keypoints in RGB images and uses their 3D positions from forward kinematics with PnP to estimate camera pose relative to the robot. Visual servoing~\cite{chaumette2006visual} uses image features to control camera motion in a closed loop, reducing the error between observed and desired image features. Building on these principles, \ours reads end effector keypoints from frozen VLA features and computes their reference image positions from the current robot configuration. This shares visual computation with action inference, avoiding a separate backbone for keypoint detection.

Camera geometry also helps align images from different viewpoints. Homography warping~\cite{hartley2004multiple} aligns views of planar scenes or views sharing a camera center. Camera translation in scenes with depth variation introduces parallax, limiting alignment by a single homography. Warping also cannot recover content outside its source images.

% In our setting, most arm-joint keypoints used by DREAM lie outside the external camera view. \ours therefore reads end-effector keypoints from frozen VLA features and computes their reference image positions from the current robot configuration.

%% file: sec/3_preliminary.tex
\section{Preliminary: Camera Alignment Objectives}
\label{sec:preliminary}

\begin{table}[t]
  \centering
  \caption{\textbf{Success rate (\%) by camera-control objective.}
  Centering targets the grasp point, object center, or their image midpoint. All corrections use ground-truth geometry.}
  \vspace{-2ex}
  % Gripper/Object centering centers the grasp point/object center,
  % respectively; Midpoint centering centers the image midpoint between the grasp point and object center.
  % All corrections use ground-truth geometry, and the policy is frozen.}
  \label{tab:prelim_objectives}
  \small
  \begin{tabular}{@{}lcc@{}}
    \toprule
    Camera objective & LIBERO-Object & LIBERO-Long \\
    \midrule
    No correction & 12.0 & 14.0 \\
    Gripper centering & 2.0 & 46.0 \\
    Object centering & 4.0 & 38.0 \\
    Midpoint centering & 0.0 & 37.0 \\
    Training orientation & \textbf{99.0} & \textbf{92.0} \\
    \bottomrule
  \end{tabular}
\end{table}

% We analyze how camera correction and the choice of alignment target affect the task success of a frozen VLA. Taking the uncorrected camera perturbation as the baseline, we compare centering on the gripper or the target object with restoring the training-camera geometry.

We examine how much camera correction improves task success for a frozen VLA and which alignment target is most effective for performance recovery. The evaluated conditions include centering on the gripper, the target object, or their image midpoint, and restoration of the training camera orientation.
% Visual examples of these conditions are provided in the appendix.

We evaluate OpenVLA-OFT~\cite{kim2025oft} on LIBERO-Object and LIBERO-Long~\cite{liu2023libero}, using 10 tasks with 10 initial states per task. 
The camera center and focal length are fixed to the training setting, and we apply pan and tilt perturbations whose magnitudes are sampled uniformly from $10^\circ$ to $20^\circ$. All conditions share identical initial states, scenes, and camera perturbations. We use ground truth geometry to exclude the effect of geometry estimation errors.

Each centering strategy updates the camera orientation and captures a new image before the policy predicts each action chunk. Training orientation restores the camera before the policy predicts the first action chunk and holds it fixed throughout execution. Without correction, the camera retains its initial perturbed orientation.

% As shown in \cref{tab:prelim_objectives}, the centering strategies improve success over no correction on LIBERO-Long but fall below it on LIBERO-Object. Restoring the training camera orientation improves success over no correction by 87.0 percentage points (pp) on LIBERO-Object and 78.0 pp on LIBERO-Long, substantially outperforming the continuous centering strategies. These results support using the training camera geometry as the alignment objective of \ours.

As shown in \cref{tab:prelim_objectives}, restoring the training camera orientation improves success over no correction by 87.0 percentage points (pp) on LIBERO-Object and 78.0 pp on LIBERO-Long, substantially outperforming all three centering strategies. Centering even falls below no correction on LIBERO-Object, which consists entirely of basket-placement tasks: as the camera follows the grasped object, the stationary basket drifts across the image, and the policy fails to place the object. This suggests that keeping task content visible is \textit{insufficient}, as the policy appears to rely on where this content lies in the image. We therefore align the camera to the training camera geometry, which preserves these content positions.

% As shown in \cref{tab:prelim_objectives}, every centering condition improves the success rate over no correction. The three centering conditions perform similarly to one another, whereas restoring the training-camera geometry achieves the highest success rate on both suites, exceeding no correction by 87.0 percentage points on LIBERO-Object and 78.0 percentage points on LIBERO-Long. This shows that, in our setting, recovering the observation geometry of the training camera is more effective for restoring task performance than continuously centering a target, which supports adopting it as the alignment objective of \ours.

%% file: sec/4_method.tex
\section{Method}
\label{sec:method}

\subsection{Overview}

\begin{figure*}[t]
    \centering
    \includegraphics[width=0.95\linewidth]{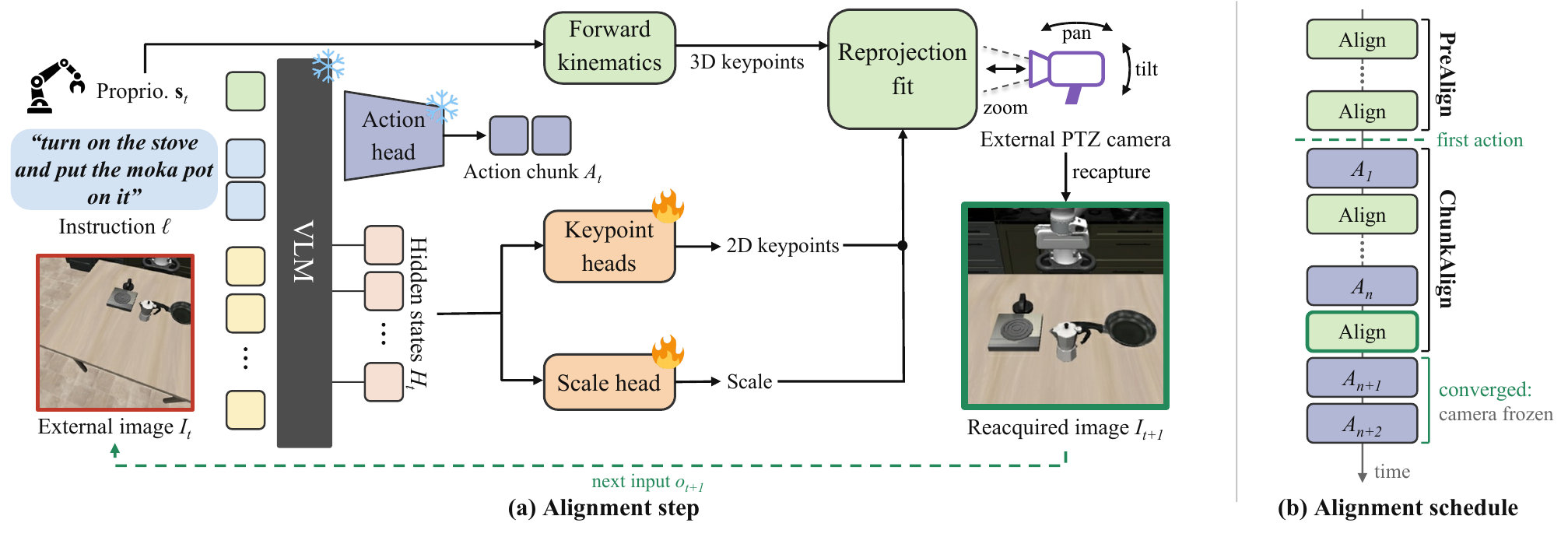}
    \vspace{-0.35cm}
    \caption{\textbf{Method overview of \ours.} (a) \emph{Alignment step.} Lightweight heads predict 2D keypoints and scale from frozen VLA features. Matching 2D predictions to 3D keypoints from forward kinematics guides pan and tilt; scale sets the initial zoom.
    (b) \emph{Alignment schedule.} PreAlign aligns before manipulation; ChunkAlign corrects residuals between action chunks until convergence.}
    \label{fig:method}
\end{figure*}

\ours combines visual features from a frozen VLA with proprioception to align external camera observations with the geometry of the training camera. We model camera misalignment through pan and tilt rotations and focal length scaling, assuming a fixed camera center and unchanged remaining intrinsics, including the principal point.

% At policy query $t$, 
At the $t$-th policy inference, the policy receives an external image $I_t$, a wrist image $I_t^w$, proprioceptive state $\mathbf{s}_t$ comprising the end effector pose and gripper finger positions, and a language instruction $\ell$. During this forward pass, we extract the final hidden states $H_t$ corresponding to the external image tokens and reuse them in a lightweight prediction module:

\begin{equation}\label{eq:overview}
\begin{aligned}
o_t = (I_t, I_t^w, \mathbf{s}_t), \\
(A_t, H_t) = \pi_\theta(o_t, \ell), \\
(\widehat{U}_t, \mathbf{q}_t, \hat{\kappa}) = D_\phi(H_t).
\end{aligned}
\end{equation}

Here, $A_t$ is the action chunk, $\widehat{U}_t=\{\hat{\mathbf{u}}_{tk}\}_{k=1}^{4}$ contains predicted image coordinates of four end effector keypoints, $\mathbf{q}_t=\{q_{tk}\}_{k=1}^{4}$ contains their scores for frame inclusion (Sec.~\ref{sec:keypoint_decoding}), and $\hat{\kappa}$ is a focal scale correction factor (Sec.~\ref{sec:scale_estimation}). We train only the prediction module parameters $\phi$, keeping the policy parameters $\theta$ frozen (Sec.~\ref{sec:training}).

The controller estimates pan and tilt misalignment from predicted image coordinates and their corresponding 3D positions computed from proprioception (Sec.~\ref{sec:camera_control}).
The predicted focal scale correction sets zoom at initialization. PreAlign corrects pan and tilt before execution, and ChunkAlign refines the remaining errors between action chunks
(Sec.~\ref{sec:alignment}, Fig.~\ref{fig:method}(b)).
% Algorithm~\ref{alg:pair} summarizes the full procedure.
At inference, the controller uses only the current observations and the intrinsics and extrinsics of the training camera. Only the external camera is controlled; the wrist image remains unchanged.

\subsection{Keypoint Decoding and Scoring}
\label{sec:keypoint_decoding}

Most arm-joint keypoints lie outside the external camera view in our setting. We therefore use four end effector keypoints: the left and right finger mounting points, the wrist origin, and the grasp point. 

% Each keypoint has an \textbf{independent linear head} whose parameters are shared across all patch tokens of the external image. 
Each keypoint has an \textbf{independent linear head} that maps every patch token in $H_t$ to a logit. Since $H_t$ is already computed during action inference, keypoint prediction requires no additional visual backbone. Let $s_{tkp}$ denote the logit for keypoint $k$ at patch $p$. We identify the patch $p^{*}_{tk}$ with the largest logit and record its value $m_{tk}$:
% The decoder first identifies the patch $p^{*}_{tk}$ with the largest logit and records its value $m_{tk}$:
\begin{equation}
p^*_{tk} = \arg\max_p s_{tkp},
\qquad
m_{tk} = s_{tkp^*_{tk}}.
\end{equation}
To avoid restricting predictions to patch centers, we apply a softmax over the $3\times3$ neighborhood around $p^*_{tk}$, using only patches within the patch grid, and take a weighted average of the patch center coordinates to obtain $\hat{\mathbf{u}}_{tk}$. 

% Using the selected patch center as the prediction would quantize coordinates to patch centers, limiting localization precision to the patch spacing. We therefore compute softmax weights over the valid $3\times3$ neighborhood around the selected patch and take a weighted average of the patch center coordinates to obtain a continuous image coordinate $\hat{\mathbf{u}}_{tk}$.
% The results for the four keypoints form the coordinate set $\widehat{U}_t$.

% The decoder returns a coordinate even when a keypoint lies outside the image. We therefore map $m_{tk}$ to a score $q_{tk}$ using a sigmoid fitted independently for each keypoint. The score estimates whether the keypoint lies in front of the camera and projects within the image bounds; it does not model physical occlusion. Coordinates and scores derive from the same patch logits, without a separate presence head. The controller uses the scores to select and weight correspondences for geometric estimation.

The decoder returns a coordinate even when a keypoint lies outside the image. We map $m_{tk}$ to $q_{tk}$ using a sigmoid fitted separately for each keypoint to account for differences in logit scale. The score estimates whether the keypoint lies in front of the camera and projects within image bounds; it does not model physical occlusion. Coordinates and scores derive from the same patch logits, without a separate presence head. The controller uses the scores to select and weight correspondences for geometric estimation.

% The local decoding procedure returns a coordinate even when the keypoint lies outside the image. We therefore calibrate the maximum logit $m_{tk}$ using a sigmoid fitted independently for each keypoint on a separate calibration set. The resulting score $q_{tk}$ estimates whether the keypoint lies in front of the camera and projects within the image bounds; it does not model physical occlusion.

% Both coordinate estimates and scores derive from the same patch logits, without a separate presence head. The controller uses these scores to select and weight correspondences and to check whether enough candidate correspondences are available for geometric estimation.

\subsection{Scale Estimation}
\label{sec:scale_estimation}

We apply mean pooling to the hidden states $H_t$. We normalize it using the mean and standard deviation of the training set to obtain $\bar{\mathbf{h}}_t$. An MLP predicts the log correction, and exponentiation gives a positive factor:

\begin{equation}
\hat{\kappa}_t = \exp\!\left(\operatorname{MLP}(\bar{\mathbf{h}}_t)\right).
\end{equation}

The prediction target is $\hat{\kappa}_t=f_0/f_t$, where $f_0$ and $f_t$ are the training and current camera focal lengths, respectively. This factor specifies a focal length correction at a fixed camera center. The scale estimate obtained during initialization by $\hat{\kappa}$ and hold it during subsequent pan and tilt corrections. 

\subsection{Geometry-Based Camera Control}
\label{sec:camera_control}

To restore the training camera orientation, We estimate the pan and tilt offset $\boldsymbol{\delta}$ of the deployed camera by fitting the predicted keypoints to the known 3D geometry of the robot. We compute 3D keypoints $\mathbf{X}_{tk}$ from the end effector pose and gripper finger positions, in the training camera frame. Pan rotates the camera about the world vertical axis, followed by tilt about its local horizontal axis. Modeling the command $\mathbf{c}_t$ as additive to the offset, the current orientation is $\boldsymbol{\delta}+\mathbf{c}_t$.

Let $\mathcal{P}(\mathbf{X};\boldsymbol{\theta},\kappa)$ project $\mathbf{X}$ through a camera at the training camera center with orientation offset $\boldsymbol{\theta}$ and focal length $f_0/\kappa$. With the known training intrinsics and pose, $\mathcal{P}_0=\mathcal{P}(\,\cdot\,;\mathbf{0},1)$ gives the reference image positions for the current robot state, $\mathbf{u}_{tk}^{\mathrm{ref}}=\mathcal{P}_0(\mathbf{X}_{tk})$. Coordinates and projections use the policy input resolution.

We retain keypoints with sufficient scores, $\mathcal{K}_t=\{k:q_{tk}\geq\tau\}$. The scale head predicts the initialization correction factor $\hat{\kappa}$ (Sec.~\ref{sec:alignment}), fixing the estimated focal length before zoom at $f_0/\hat{\kappa}$. 
To match the focal length $f_0/\hat{\kappa}$ used by $\mathcal{P}$, we remove the effect of the applied zoom $z_t$ from the predicted keypoints, yielding $\tilde{\mathbf{u}}_{tk}=\mathbf{p}_0+(\hat{\mathbf{u}}_{tk}-\mathbf{p}_0)/z_t$, where $\mathbf{p}_0$ is the principal point. We then estimate the offset from these coordinates and the synchronized robot state:

\begin{equation}\label{eq:residual}
\begin{aligned}
\hat{\boldsymbol{\delta}}_t
&=\operatorname*{arg\,min}_{\boldsymbol{\delta}}
\sum_{k\in\mathcal{K}_t}
\rho\!\left(\mathbf{r}_{tk}(\boldsymbol{\delta})\right),\\
\mathbf{r}_{tk}(\boldsymbol{\delta})
&=\sqrt{q_{tk}}
\left[
\tilde{\mathbf{u}}_{tk}
-
\mathcal{P}\!\left(
\mathbf{X}_{tk};
\boldsymbol{\delta}+\mathbf{c}_t,\hat{\kappa}
\right)
\right],
\end{aligned}
\end{equation}
where $\rho$ is the soft $L_1$ loss applied to each coordinate. The controller accepts the estimate only when $|\mathcal{K}_t|\geq 2$ and the weighted reprojection RMS is at most a threshold $\gamma$, and then commands $-\hat{\boldsymbol{\delta}}_t$ to cancel the offset.

\begin{table*}[t]
  \centering
  \caption{\textbf{Success rate (\%) under camera perturbations on LIBERO.}
  S/M/L denote the perturbation magnitude. All Suites averages the four
  suites, and Avg averages its three levels. 
  % \ours runs PreAlign followed by ChunkAlign.
Best results per column within each policy are bold.} % 어떻게 포장해 설명할지
\vspace{-1ex}
  \label{tab:main_results}
  \small
  \setlength{\tabcolsep}{3.5pt}
  \setlength{\aboverulesep}{0pt}
  \setlength{\belowrulesep}{0pt}
  \renewcommand{\arraystretch}{1.2}
  \begin{tabular}{l|l|ccc|ccc|ccc|ccc|cccc}
    \toprule
    & & \multicolumn{3}{c|}{LIBERO-Spatial} & \multicolumn{3}{c|}{LIBERO-Object} & \multicolumn{3}{c|}{LIBERO-Goal} & \multicolumn{3}{c|}{LIBERO-Long} & \multicolumn{4}{c}{All Suites} \\
    \cmidrule(lr){3-5} \cmidrule(lr){6-8} \cmidrule(lr){9-11} \cmidrule(lr){12-14} \cmidrule(lr){15-18}
    & Method & S & M & L & S & M & L & S & M & L & S & M & L & S & M & L & Avg \\
    \midrule
    \multirow{4}{*}{\rotatebox[origin=c]{90}{\scriptsize OpenVLA-OFT}} & None & 97.4 & 95.2 & 89.8 & 91.8 & 50.2 & 15.0 & 95.4 & 88.0 & 77.2 & 81.2 & 48.4 & 15.6 & 91.5 & 70.5 & 49.4 & 70.4 \\
     & Random & 96.2 & 94.2 & 89.4 & 74.8 & 45.8 & 12.2 & 94.2 & 86.8 & 76.4 & 63.6 & 44.4 & 13.8 & 82.2 & 67.8 & 48.0 & 66.0 \\
     & AnyCamVLA~\cite{heo2026anycamvla} & \textbf{99.0} & 98.4 & 93.4 & \textbf{98.2} & 97.0 & 90.6 & 96.8 & 96.2 & 89.8 & 91.4 & 86.8 & 73.4 & 96.4 & 94.6 & 86.8 & 92.6 \\
     & \ours (ours) & 98.1 & \textbf{98.5} & \textbf{98.3} & 97.8 & \textbf{97.3} & \textbf{93.1} & \textbf{97.3} & \textbf{96.7} & \textbf{96.9} & \textbf{93.9} & \textbf{90.7} & \textbf{84.7} & \textbf{96.8} & \textbf{95.8} & \textbf{93.3} & \textbf{95.3} \\
    \midrule
    \multirow{4}{*}{\rotatebox[origin=c]{90}{\pihalf}} & None & 98.0 & 98.2 & 85.8 & 98.6 & 94.4 & 89.6 & 96.4 & 93.4 & 81.2 & 89.6 & 77.6 & 54.0 & 95.7 & 90.9 & 77.7 & 88.1 \\
     & Random & 98.0 & 97.0 & 83.0 & 97.4 & 93.6 & 83.2 & 96.2 & 90.4 & 79.6 & 84.4 & 73.4 & 53.6 & 94.0 & 88.6 & 74.9 & 85.8 \\
     & AnyCamVLA~\cite{heo2026anycamvla} & 98.6 & \textbf{99.4} & 94.2 & \textbf{99.2} & 98.2 & \textbf{98.6} & 97.6 & 97.2 & 94.0 & 90.8 & 91.2 & 81.4 & 96.6 & 96.5 & 92.1 & 95.0 \\
     & \ours (ours) & \textbf{98.9} & 98.6 & \textbf{97.9} & 98.8 & \textbf{98.5} & 96.9 & \textbf{98.3} & \textbf{97.6} & \textbf{97.8} & \textbf{91.7} & \textbf{91.6} & \textbf{87.9} & \textbf{96.9} & \textbf{96.6} & \textbf{95.1} & \textbf{96.2} \\

    \midrule
    \multirow{4}{*}{\rotatebox[origin=c]{90}{X-VLA}} & None & 46.0 & 9.6 & 3.8 & 33.2 & 21.4 & 4.2 & 62.6 & 33.4 & 3.4 & 35.0 & 6.2 & 1.4 & 44.2 & 17.7 & 3.2 & 21.7 \\
     & Random & 35.8 & 13.4 & 1.4 & 37.2 & 19.8 & 4.6 & 49.4 & 26.4 & 5.6 & 27.8 & 9.6 & 1.2 & 37.6 & 17.3 & 3.2 & 19.4 \\
     & AnyCamVLA~\cite{heo2026anycamvla} & 92.8 & 82.6 & 41.2 & 79.2 & 67.2 & 47.6 & \textbf{98.8} & 93.4 & 77.8 & 74.6 & 67.0 & 48.4 & 86.4 & 77.6 & 53.8 & 72.6 \\ 
     & \ours (ours) & \textbf{97.1} & \textbf{96.5} & \textbf{96.3} & \textbf{92.3} & \textbf{91.5} & \textbf{92.1} & 98.5 & \textbf{97.5} & \textbf{96.5} & \textbf{88.7} & \textbf{84.3} & \textbf{79.9} & \textbf{94.2} & \textbf{92.5} & \textbf{91.2} & \textbf{92.6} \\

    \bottomrule
  \end{tabular}
  \vspace{-2.5ex}
\end{table*}

\subsection{PreAlign and ChunkAlign}
\label{sec:alignment}

\noindent\textbf{Initialization.\quad}
We retain the mount observation ($\mathbf{c}^{(0)}=\mathbf{0}$, $z^{(0)}=1$) as view 0. If the geometric estimate from view 0 is rejected, Gripper Search captures a new observation and repeats the estimation at each of up to eight pan--tilt offsets relative to the initial mount, following a fixed order while the robot is paused.
Once an estimate is accepted, the corresponding view provides $\hat{\boldsymbol{\delta}}_{\mathrm{init}}$ and $\hat{\kappa}$ for initialization. We set $z_{\mathrm{init}}=\hat{\kappa}$  to correct the focal length. 
PreAlign then starts from this initialization view.

\noindent\textbf{Alignment step.\quad}
PreAlign and ChunkAlign share an alignment step but apply it at different times. 
For a view captured at pan--tilt command $\mathbf{c}$ with geometric estimate $\hat{\boldsymbol{\delta}}$ (Sec.~\ref{sec:camera_control}), the residual on axis $a\in\{\mathrm{pan},\mathrm{tilt}\}$ is $e_a=\hat{\delta}_a+c_a$.
Each step removes the residual on each axis where it reaches the hold threshold $\epsilon$:
\begin{equation}\label{eq:align_step}
\operatorname{Align}(\mathbf{c},\hat{\boldsymbol{\delta}})_a=
\begin{cases}
-\hat{\boldsymbol{\delta}_a}, & \text{if } \hat{\boldsymbol{\delta}} \text{ is accepted and } |e_a|\geq\epsilon,\\
c_a, & \text{otherwise}.
\end{cases}
\end{equation}

The hold threshold $\epsilon$ suppresses camera motion from estimation noise. The command is clipped to the actuator range and applied before the next observation.

\noindent\textbf{PreAlign.\quad}
Starting from the initialization view, PreAlign applies Eq.~\ref{eq:align_step} for up to $N$ recaptures before manipulation while the robot is paused. 
Each recaptured view requires one additional policy forward pass to obtain a geometric estimate, denoted by $\hat{\boldsymbol{\delta}}^{(n)}$ for view $n$.

% Each recaptured view $n$ yields an estimate $\hat{\boldsymbol{\delta}}^{(n)}$. Each search or recaptured view requires one additional policy forward pass.

All views share the same 3D keypoint positions and reference coordinates $\mathbf{u}^{\mathrm{ref}}_k$. We define the keypoint alignment error $d_i$ as the median Euclidean distance between predicted and reference coordinates over keypoints with scores at least $\tau$, setting $d_i=\infty$ if fewer than two qualify.

PreAlign stops when the next alignment step would leave the command unchanged or the new view has $d_n>d_0$. It selects the view minimizing $d_i$ among view 0 and recaptured views, excluding search views. Execution begins with the selected view's camera settings and action chunk.

\noindent\textbf{ChunkAlign.\quad}
ChunkAlign starts from the camera settings selected by PreAlign and updates pan and tilt between action chunks:
\begin{equation}\label{eq:chunkalign_step}
\mathbf{c}_{t+1}=\operatorname{Align}(\mathbf{c}_t,\hat{\boldsymbol{\delta}}_t),
\qquad t=1,2,\dots
\end{equation}
Action chunk $A_t$ uses the current observation; the updated command applies to the next observation. ChunkAlign reuses the features computed for each action chunk without additional policy forward passes. Zoom remains at the setting chosen at initialization.

% Updates stop when an accepted estimate satisfies $\mathrm{RMS}_t\leq\eta$ and $|\hat{\delta}_{ta}+c_{ta}|<\epsilon$ for both axes. An unchanged command caused by command saturation alone does not establish convergence. After convergence, the camera remains fixed for the rest of the episode. Rejected estimates hold the command for that step, and estimation is retried at subsequent policy queries until convergence or episode termination.
% The camera remains fixed for the rest of the episode once an accepted estimate satisfies $\mathrm{RMS}_t\leq\eta$ and $|\hat{\delta}_{ta}+c_{ta}|<\epsilon$ for both axes. Rejected estimates hold the command, with estimation retried at subsequent policy inference until convergence or episode termination.

ChunkAlign converges once an accepted estimate has a weighted reprojection RMS of at most a stricter threshold $\eta$ and $|\hat{\delta}_{ta}+c_{ta}|<\epsilon$ for both axes. The camera then remains fixed for the rest of the episode. 
When an estimate is rejected, the command is held and estimation is retried at each subsequent policy inference until ChunkAlign converges or the episode ends.

\subsection{Training and Objectives}
\label{sec:training}

For each policy and task suite, we train the keypoint heads and scale head with the VLA frozen. Keypoint labels are generated from robot states and ground truth camera geometry, with frame inclusion defined in Sec.~\ref{sec:keypoint_decoding}.

Spatial cross entropy supervises the target patch for each keypoint within the frame, while class weighted binary cross entropy supervises all patches for every keypoint. All patches receive negative labels for keypoints outside the frame. The scale head minimizes a SmoothL1 loss against the ground truth log correction factor $\log\kappa$. 

After keypoint training, we fit the sigmoids in Sec.~\ref{sec:keypoint_decoding} on initial states excluded from head training and keep them fixed during inference.

%% file: sec/5_experiments.tex
\section{Experiments}
\label{sec:experiments}

% Implementation Details
\subsection{Implementation Details}
\label{sec:impl}

\noindent\textbf{Evaluation Setup.\quad}
We evaluate \ours on four LIBERO suites (Spatial, Object, Goal, and Long; 10 tasks each), using OpenVLA-OFT~\cite{kim2025oft}, $\pi_{0.5}$~\cite{black2025pi05}, and X-VLA~\cite{zheng2025xvla}. OpenVLA-OFT uses suite-specific checkpoints, while $\pi_{0.5}$ and X-VLA each use one checkpoint across suites. For each policy, method, and camera condition, we evaluate the same 50 canonical initial states per task with matched perturbation magnitudes.

\noindent\textbf{Baselines.\quad}
We compare \ours with None, Random, AnyCamVLA~\cite{heo2026anycamvla}, and Homography. None (no correction) directly uses observations from the fixed perturbed camera. Random applies a single pan and tilt adjustment of $\pm5^\circ$ per axis with independently sampled signs before the first action, then fixes the camera. AnyCamVLA synthesizes the training camera view from external and wrist images; Homography, used in \cref{tab:exp4_visibility}, approximates it by warping the external image. Both correct the external image at every policy query while keeping the camera fixed. Unless noted otherwise, both use ground-truth test camera parameters, which \ours does not access. All methods use the same frozen policy and original wrist image.

\noindent\textbf{Training and Implementation.\quad}
For each policy and suite, we collect clean rollouts and capture reference and randomly perturbed views of the same simulator states for training. Perturbations span pan and tilt within $\pm20^\circ$ and focal length multipliers in $[0.67,2.0]$, with a fixed camera center. We allow up to $N=3$ PreAlign rounds and use identical optimization and controller settings across policies and suites. Inference runs on an NVIDIA RTX A6000 GPU. Detailed data collection, training, controller, and rendering settings are provided in the supplementary material.

\begin{figure}[t]
  \centering
  \vspace{-0.3cm}
  \includegraphics[width=\columnwidth]{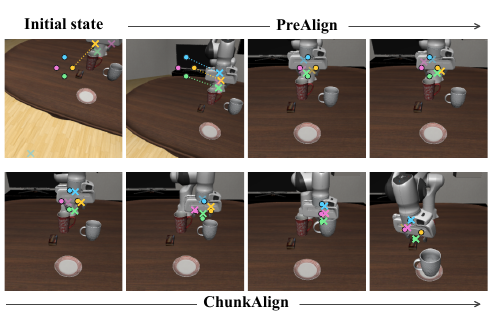}
  \vspace{-0.8cm}
  \caption{\textbf{Qualitative result of \ours.}
    PreAlign corrects the initial view, and ChunkAlign maintains alignment during execution.
    $\times$ : predicted keypoints. $\circ$ : reference projections.}
  \label{fig:alignment_sequence}
  \vspace{-2ex}
\end{figure}

% Exp1: Recovery under Camera Perturbations
% VLA Performance under 
\subsection{VLA Robustness to Camera Perturbations}
\label{sec:exp1}
\noindent\textbf{Recovery under Camera Perturbations.\quad}
Tab.~\ref{tab:main_results} evaluates recovery under three levels of combined camera perturbations (S/M/L), combining pan and tilt amplitudes of $5^\circ/10^\circ/20^\circ$ with $1.10\mathord{\times}/1.25\mathord{\times}/1.50\mathord{\times}$ zoom-ins and zoom-outs, respectively.

% Across all suites and perturbation levels, \ours achieves the highest average success for each policy: 95.3\% for OpenVLA-OFT, 96.2\% for $\pi_{0.5}$, and 92.6\% for X-VLA. For X-VLA under large perturbations, \ours achieves 91.2\% success compared with 53.8\% for AnyCamVLA. Although synthesized views improve success, the remaining gap highlights limitations of view synthesis under large perturbations. Additional results on residual camera errors and 2D keypoint alignment are provided in the appendix.

% \ours achieves the highest average success for each policy, with its largest gains over AnyCamVLA under large perturbations. The gain over AnyCamVLA, averaged across all suites, increases from S to L for every policy: from 0.4 to 6.5pp for OpenVLA-OFT, 0.3 to 3.0pp for \pihalf, and 7.8 to 37.4pp for X-VLA. These gains are achieved without the ground-truth test camera parameters used by AnyCamVLA. 
% Although synthesized views improve success, AnyCamVLA's success for OpenVLA-OFT and \pihalf drops as the extrapolation range increases, highlighting limitations of view synthesis under large perturbations.
% Physical reacquisition captures missing regions and maintains stable success across these directions. 
\begin{figure}[t]
  \centering
  \includegraphics[width=\columnwidth]{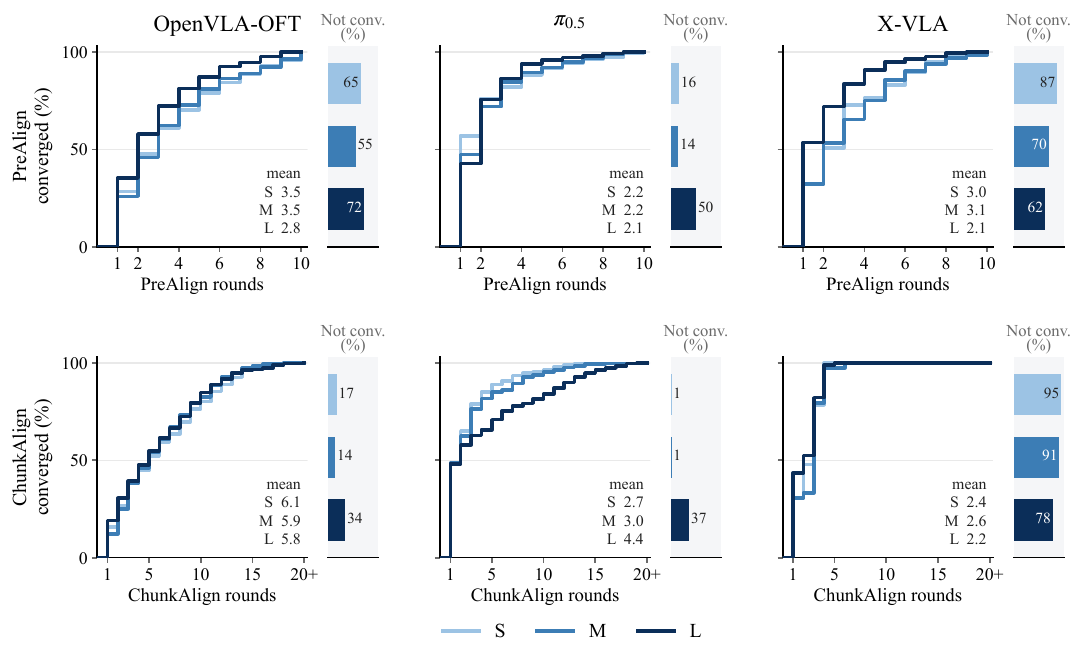}
  \vspace{-0.8cm}
  \caption{\textbf{Alignment convergence on successful LIBERO-Object rollouts.}
  \textbf{Top: PreAlign (capped at 10 rounds); bottom: ChunkAlign.} Curves: cumulative distributions over converged rollouts. Side bars: nonconvergence rates over successful rollouts.}
  \vspace{-1ex}
  \label{fig:convergence_graph}
\end{figure}

\ours achieves the highest average success for each policy. Its gain over AnyCamVLA, averaged across all suites, increases from S to L for every policy: from 0.4 to 6.5 pp for OpenVLA-OFT, 0.3 to 3.0 pp for \pihalf, and 7.8 to 37.4 pp for X-VLA. These gains require no ground-truth test camera parameters, unlike AnyCamVLA.
Although synthesized views improve success, AnyCamVLA's success for OpenVLA-OFT and \pihalf drops as the extrapolation range increases, whereas physical reacquisition captures missing regions and maintains stable success. 
While zooming in (narrow field of view) and out (small target) pose different challenges, \ours's gain is consistent across two cases. 
Results on residual camera errors and 2D keypoint alignment are provided in the supplementary material.

%The gain is not specific to one zoom direction: restoring the view by zooming in or zooming out yields comparable improvements. 

\begin{table}[t]
    \centering
    \caption{\textbf{Success rates (\%) under initial visibility loss.} \textbf{H}: Homography; \textbf{A}: AnyCamVLA; \textbf{V}: \ours. For H/A, Estimated uses V's first accepted camera estimate, held fixed thereafter.}
    \vspace{-2ex}
    \label{tab:exp4_visibility}
    \setlength{\tabcolsep}{3pt}
    \renewcommand{\arraystretch}{1.2}
    \setlength{\aboverulesep}{0pt}
    \setlength{\belowrulesep}{0pt}
    \resizebox{0.9\columnwidth}{!}{%
    \begin{tabular}{@{}c|c|c|ccc|ccc@{}}
        \toprule
        \multirow{2}{*}{}
        & \multirow{2}{*}[-1.5pt]{\shortstack{Initially\\out of view}}
        & \multirow{2}{*}[-1.5pt]{\shortstack{No\\corr.}}
        & \multicolumn{3}{c}{GT}
        & \multicolumn{3}{c}{Estimated} \\
        \cmidrule(lr){4-6}
        \cmidrule(lr){7-9}
        & & & H & A & V & H & A & V \\
        \midrule

        \multirow{6}{*}{\rotatebox[origin=c]{90}{OpenVLA-OFT}}
        & Gripper (partial)
        & 19.8 & 4.6 & 86.0 & \textbf{97.6}
        & 3.4 & 77.4 & \textbf{97.4} \\
        & Object (partial)
        & 55.1 & 63.9 & 83.9 & \textbf{97.5}
        & 63.9 & 87.0 & \textbf{97.5} \\
        & Gripper (absent)
        & 30.4 & 77.6 & 96.8 & \textbf{97.6}
        & 63.8 & 58.2 & \textbf{96.0} \\
        & Object (absent)
        & 36.6 & 70.2 & 88.6 & \textbf{97.6}
        & 71.0 & 80.6 & \textbf{97.6} \\
        & Both (absent)
        & 5.6 & 3.8 & 80.4 & \textbf{97.6}
        & 10.6 & 10.2 & \textbf{94.2} \\
        \cmidrule(l){2-9}
        & Average
        & 29.5 & 44.0 & 87.1 & \textbf{97.6}
        & 42.5 & 62.7 & \textbf{96.5} \\
        \midrule

        \multirow{6}{*}{\rotatebox[origin=c]{90}{$\pi_{0.5}$}}
        & Gripper (partial)
        & 94.2 & 97.0 & 96.0 & \textbf{99.4}
        & 94.6 & 95.6 & \textbf{99.2} \\
        & Object (partial)
        & 78.2 & 98.4 & \textbf{99.1} & \textbf{99.1}
        & 97.5 & \textbf{99.1} & 98.7 \\
        & Gripper (absent)
        & 88.0 & 98.0 & 98.8 & \textbf{99.4}
        & 98.2 & 98.8 & \textbf{99.4} \\
        & Object (absent)
        & 82.6 & 96.8 & 98.4 & \textbf{99.4}
        & 96.6 & 96.4 & \textbf{99.2} \\
        & Both (absent)
        & 92.0 & 91.8 & 96.0 & \textbf{99.4}
        & 95.6 & 92.8 & \textbf{99.0} \\
        \cmidrule(l){2-9}
        & Average
        & 87.0 & 96.4 & 97.7 & \textbf{99.3}
        & 96.5 & 96.5 & \textbf{99.1} \\
        \midrule

        \multirow{6}{*}{\rotatebox[origin=c]{90}{X-VLA}}
        & Gripper (partial)
        & 0.0 & 65.4 & 20.8 & \textbf{97.8}
        & 32.2 & 20.8 & \textbf{88.6} \\
        & Object (partial)
        & 0.0 & 36.1 & 40.2 & \textbf{97.2}
        & 18.7 & 38.9 & \textbf{94.6} \\
        & Gripper (absent)
        & 14.6 & 87.8 & 97.6 & \textbf{97.8}
        & 54.8 & 82.2 & \textbf{93.4} \\
        & Object (absent)
        & 0.0 & 5.0 & 38.0 & \textbf{97.8}
        & 2.2 & 39.0 & \textbf{95.2} \\
        & Both (absent)
        & 0.8 & 0.2 & 35.8 & \textbf{97.8}
        & 0.8 & 11.8 & \textbf{92.0} \\
        \cmidrule(l){2-9}
        & Average
        & 3.1 & 38.9 & 46.5 & \textbf{97.7}
        & 21.7 & 38.5 & \textbf{92.8} \\
        \bottomrule
    \end{tabular}%
    }
\end{table}

\begin{table*}[t]
\centering
\small
\setlength{\tabcolsep}{3pt}
\renewcommand{\arraystretch}{1.15}
\caption{\textbf{Success rate (\%) under camera position changes on LIBERO-Object.}
Each entry averages over S/M/L angular perturbations at each displaced position.
None: no correction. \textbf{V}: \ours.
AnyCamVLA uses ground-truth parameters (\textbf{A(GT)}) or V's first accepted estimate (\textbf{A(Esti.)}), without further external camera motion. Axial percentages are relative to the initial camera-target distance $d_{\mathrm{ref}}$.}

\vspace{-2ex}
\label{tab:exp6_position}
% \resizebox{\textwidth}{!}{%
\begin{tabular}{llcccc|cccc|cccc}
\toprule
\multicolumn{1}{c}{%
  \multirow{2}{*}[-5pt]{\shortstack{Position\\change}}%
}
& \multicolumn{1}{c}{%
  \multirow{2}{*}[-5pt]{\shortstack{Displace-\\ment}}%
}
& \multicolumn{4}{c|}{OpenVLA-OFT~\cite{kim2025oft}}
& \multicolumn{4}{c|}{$\pi_{0.5}$~\cite{black2025pi05}}
& \multicolumn{4}{c}{X-VLA~\cite{zheng2025xvla}} \\
\cmidrule(lr){3-6}
\cmidrule(lr){7-10}
\cmidrule(lr){11-14}
& & None & A(GT) & A(Esti.) & V
  & None & A(GT) & A(Esti.) & V
  & None & A(GT) & A(Esti.) & V \\
\midrule
\multirow{3}{*}{Orbit}
& $\pm 5^\circ$
& 46.9 & 87.7 & 75.6 & \textbf{96.1}
& 91.1 & 97.2 & 96.4 & \textbf{98.7}
& 12.3 & 56.3 & 45.9 & \textbf{81.8} \\
& $\pm 10^\circ$
& 43.0 & 81.9 & 74.6 & \textbf{92.7}
& 88.4 & 95.9 & 96.1 & \textbf{98.3}
& 13.1 & 53.3 & 35.7 & \textbf{60.3} \\
& $\pm 20^\circ$
& 32.9 & 69.9 & 66.5 & \textbf{83.5}
& 83.2 & 92.8 & 94.1 & \textbf{97.1}
& 9.2 & \textbf{45.7} & 20.1 & 32.9 \\
\midrule
\multirow{3}{*}{Axial Retreat}
& $1.10d_{\mathrm{ref}}$
& 47.3 & 88.5 & 78.8 & \textbf{97.5}
& 89.7 & 98.0 & 96.6 & \textbf{98.2}
& 16.5 & 58.3 & 51.1 & \textbf{92.9} \\
& $1.25d_{\mathrm{ref}}$
& 40.5 & 87.7 & 78.9 & \textbf{96.6}
& 86.1 & \textbf{97.6} & 96.6 & 97.4
& 13.9 & 55.7 & 48.1 & \textbf{89.7} \\
& $1.50d_{\mathrm{ref}}$
& 30.2 & \textbf{89.1} & 72.4 & 89.0
& 81.2 & \textbf{97.8} & 96.0 & 96.4
& 9.1 & 53.9 & 43.2 & \textbf{73.0} \\
\midrule
\multirow{3}{*}{Axial Advance}
& $0.91d_{\mathrm{ref}}$
& 46.2 & 89.0 & 73.4 & \textbf{96.1}
& 90.6 & 97.7 & 96.2 & \textbf{98.7}
& 11.3 & 58.6 & 52.9 & \textbf{93.7} \\
& $0.80d_{\mathrm{ref}}$
& 43.2 & 87.6 & 70.7 & \textbf{93.8}
& 91.5 & 98.5 & 97.1 & \textbf{98.8}
& 6.3 & 60.9 & 52.5 & \textbf{87.1} \\
& $0.67d_{\mathrm{ref}}$
& 34.3 & 83.6 & 60.4 & \textbf{90.4}
& 82.5 & 97.9 & 95.5 & \textbf{98.9}
& 0.4 & 65.2 & 44.9 & \textbf{78.7} \\
\bottomrule
\end{tabular}%
% }
\vspace{-2ex}
\end{table*}

% Fig.~\ref{fig:alignment_sequence} shows the combination in a single episode. PreAlign brings the view close to the reference before the robot acts, and ChunkAlign removes the remaining error during execution.
Fig.~\ref{fig:alignment_sequence} shows a qualitative rollout of \ours with \pihalf for the instruction ``put the white mug on the plate and put the chocolate pudding to the right of the plate.'' Although the gripper is barely visible initially, PreAlign identifies a subset of gripper keypoints and physically adjusts the camera to align them with their training camera projections. As the gripper moves, ChunkAlign repeatedly adjusts the camera between action chunks to maintain this alignment. 

% This result illustrates how \ours improves policy robustness to camera perturbations through active camera alignment. 
% Random camera adjustments provide no average improvement over no correction, supporting the importance of observation-guided alignment.

% Exp1 values from outputs/paper_tables/20261031_pair_csv/exp1_libero_main.csv
% (complete, all50 cohort; PAIR = PreAlign followed by ChunkAlign).

\vspace{0.5ex}\noindent\textbf{Alignment Convergence.\quad}
We analyze convergence on successful LIBERO-Object rollouts under the main evaluation settings while relaxing $N$ to 10. PreAlign averages 2.1--3.5 rounds among converged cases (Fig.~\ref{fig:convergence_graph}), but some outlier cases do not converge at the initial robot pose. 
% ChunkAlign may correct residual errors by re-estimating keypoints as the robot moves. We therefore use a PreAlign budget of $N=3$ to limit additional policy forward passes and startup latency. Nonconvergence in either stage does not preclude task success. 
During manipulation, changes in arm pose alter keypoint visibility, allowing ChunkAlign to refine residual pan and tilt errors using features already computed for action inference. We therefore limit PreAlign to $N=3$ rounds to reduce additional policy forward passes and startup latency, and continue alignment via ChunkAlign during execution. Nonconvergence in either stage does not preclude task success.

% Detailed convergence diagnostics are provided in the appendix.

% \noindent\textbf{Digital Correction vs. Physical Reacquisition.\quad}
% Tab.~\ref{tab:exp4_visibility} evaluates initial visibility loss on LIBERO-Object. With the camera center fixed, PTZ perturbations create five conditions of partial or complete visibility loss without physical occlusion. Mask coverage defines partial visibility (40--60\%), absence (0\%), and visibility of the unaffected gripper or object ($\geq90\%$).

\vspace{0.5ex}\noindent\textbf{Digital Correction vs. Physical Reacquisition.\quad}
Tab.~\ref{tab:exp4_visibility} evaluates five conditions of initial visibility loss on LIBERO-Object under PTZ perturbations, without camera translation or physical occlusion. Mask coverage defines partial visibility (40--60\%) and absence (0\%) of the affected gripper or object, while the other remains visible ($\geq90\%$).
% The five visibility conditions are described in detail in the appendix.

We compare \ours with Homography and AnyCamVLA using ground truth camera parameters (GT) or estimates from \ours (Estimated). For \ours, GT restores the training camera orientation and focal length initially, while Estimated uses PreAlign and ChunkAlign. When the gripper is initially absent under Estimated, Gripper Search seeks sufficient robot-keypoint evidence before alignment. Under Estimated, Homography and AnyCamVLA reuse the first accepted estimate from \ours to correct external observation. Before acceptance, they use unmodified observations.

Under Estimated, \ours achieves the highest average success for all three policies: 96.5\% for OpenVLA-OFT, 99.1\% for $\pi_{0.5}$, and 92.8\% for X-VLA. With both the gripper and object initially outside the image, \ours maintains success rates of 94.2\%, 99.0\%, and 92.0\%, respectively. The advantage of \ours over the baselines under GT indicates that camera estimation error alone does not explain the gap. Physical reacquisition can reveal task content outside the initial field of view, providing missing visual evidence for manipulation.
In addition, AnyCamVLA maintains reasonable performance under Estimated without GT, showing that \ours{} provides robot-grounded camera estimates that can support digital correction.

\subsection{Performance under Camera Position Changes}
\label{sec:exp6}

We further test whether physical recapture remains effective when the camera center is displaced. This setting is more challenging than the preceding fixed-center experiments: displacements were not included in the training and cannot be compensated for by PTZ control.

Tab.~\ref{tab:exp6_position} evaluates camera displacements on LIBERO-Object with the initial focal length fixed. We combine camera displacements around the viewing target or along the optical axis with S/M/L angular perturbations, averaging success at each displaced position. We compare None (no correction), AnyCamVLA with ground truth or estimated camera parameters, and \ours. 
% The training camera remains the alignment reference, although PTZ correction cannot restore the original camera position.

\ours achieves the highest success rate in most settings outperforming AnyCamVLA GT. With \ours, OpenVLA-OFT and \pihalf maintain average success rates of at least 83.5\% and 96.4\%, respectively, across evaluated displacements. X-VLA benefits substantially under axial shifts. Under the largest axial advance, X-VLA achieves 78.7\% with \ours, compared with 65.2\% for AnyCamVLA GT and 0.4\% without correction. This advantage suggests that \ours can recover performance under camera displacement through physical recapture, despite relying on a keypoint predictor trained with a fixed camera center.

% Fig.~\ref{fig:table4_vis} contrasts physical recapture with view synthesis. AnyCamVLA cannot recover regions unseen in its inputs, producing blurred images that hinder object localization. Nevertheless, \pihalf succeeds with these inputs, indicating that success need not imply an informative external view.

\begin{figure}[t]
  \centering
  \includegraphics[width=\columnwidth]{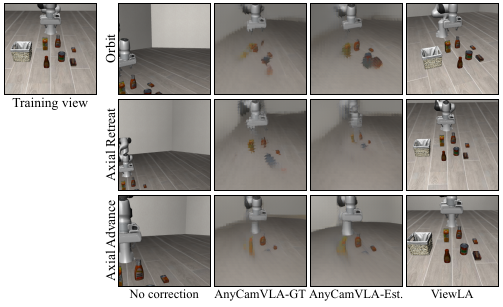}
  \vspace{-0.7cm}
  \caption{\textbf{Visualization of observations after correction under camera position change.}
    Observations on a LIBERO-Object episode with the largest displacement of each type combined with angular L perturbation. AnyCamVLA-Est. and \ours use the camera parameters estimated with the \pihalf policy.}
  \label{fig:table4_vis}
\end{figure}

Fig.~\ref{fig:table4_vis} contrasts physical recapture with view synthesis. AnyCamVLA cannot recover regions unseen in its inputs, whereas \ours physically reacquires the missing scene content. Nevertheless, \pihalf maintains high success with these synthesized inputs. 

The supplementary material complements task success by measuring the visibility and localization accuracy of the target object and gripper in each method's policy input. It reports detailed protocol, per-level success rates, and a hybrid of physical PreAlign and AnyCamVLA view synthesis.

\subsection{Ablation Studies}
\label{sec:ablation}

\noindent\textbf{Alignment Before and During Execution.\quad}
Tab.~\ref{tab:exp2_timing} compares PreAlign alone, ChunkAlign alone, and their sequential combination (\ours). PreAlign alone aligns the camera before execution and holds it fixed thereafter. ChunkAlign alone starts from the initial view and corrects the camera between action chunks until convergence.

For OpenVLA-OFT and \pihalf, either procedure alone comes within 1.2 pp of the combination. X-VLA behaves differently: ChunkAlign alone reaches only 65.9\%, compared with 91.1\% for PreAlign alone. With ChunkAlign alone, the first action chunk is inferred from the uncorrected view, and X-VLA is the policy sensitive to camera perturbations (Tab.~\ref{tab:main_results}), which suggests that errors made before the first correction are difficult to recover from. The combination is never worse than either procedure alone, and ChunkAlign adds up to 1.5 pp over PreAlign without additional policy forward passes. We therefore use PreAlign followed by ChunkAlign in all other experiments.

\noindent\textbf{Contributions of Pan--Tilt and Zoom.\quad}
We independently enable or disable pan--tilt (PT) and zoom under combined rotation and focal length perturbations (Tab.~\ref{tab:exp3_actuation}). The schedule, prediction modules, parameters, and thresholds remain fixed. Disabling PT fixes pan and tilt at zero; disabling zoom retains the perturbed focal length while preserving the scale estimate for geometric estimation.

PT alone improves success over no correction across all three policies, and adding zoom yields further average gains of 3.2 pp for OpenVLA-OFT, 3.4 pp for \pihalf, and 30.2 pp for X-VLA. Zoom alone, however, performs similarly to no correction because camera rotation remains uncorrected.

\noindent\textbf{Reusing Frozen VLA Features.\quad}
We compare frozen VLA features with separate ResNet-18~\cite{he2016resnet} and DINOv2~\cite{oquab2023dinov2} encoders for camera alignment. Frozen VLA features achieve average success within 2.2 pp of the ResNet variants while reusing computation already performed for action inference, avoiding the need to run an additional visual encoder. Detailed results are provided in the supplementary material.

\begin{table}[t]
  \centering
  \caption{\textbf{Success rate (\%) with alignment before execution, during execution, and both.} Each policy is evaluated separately on matched cases.}
  \vspace{-2ex}
  \label{tab:exp2_timing}
  \small
  \renewcommand{\arraystretch}{1.12}
  \begin{tabular}{@{}lccc@{}}
    \toprule
    Schedule & OpenVLA-OFT & \pihalf & X-VLA \\
    \midrule
    No correction & 70.4 & 88.1 & 21.7 \\
    PreAlign-only & 94.1 & 96.0 & 91.1 \\
    ChunkAlign-only & 94.6 & 96.2 & 65.9 \\
    \ours & 95.3 & 96.2 & 92.6 \\
    \bottomrule
  \end{tabular}
  \vspace{-2ex}
\end{table}

\begin{table}[t]
  \centering
  \caption{\textbf{Success rate (\%) with PT and zoom enabled independently.} Averaged over S/M/L perturbations. \xmark/\xmark{} corresponds to no correction and \cmark/\cmark{} to \ours.}
  \vspace{-2ex}
  \label{tab:exp3_actuation}
  \small
  \renewcommand{\arraystretch}{1.12}
  \begin{tabular}{@{}cc|ccc@{}}
    \toprule
    PT & Zoom & OpenVLA-OFT & \pihalf & X-VLA \\
    \midrule
    \xmark & \xmark & 70.4 & 88.1 & 21.7 \\
    \cmark & \xmark & 92.1 & 92.8 & 62.4 \\
    \xmark & \cmark & 70.6 & 87.8 & 23.0 \\
    \cmark & \cmark & \textbf{95.3} & \textbf{96.2} & \textbf{92.6} \\
    \bottomrule
  \end{tabular}
\end{table}

%% file: sec/6_conclusion.tex
\section{Conclusion}
\label{sec:conclusion}

We presented \ours, a camera control framework that recovers manipulation performance under camera perturbations while keeping the VLA policy frozen. Using the robot as a geometric reference, \ours combines a lightweight prediction module operating on frozen VLA features with proprioception to align observations with the training camera geometry. PreAlign and ChunkAlign support physical recapture before manipulation and residual correction during execution. Experiments on LIBERO demonstrate that active camera alignment substantially improves the robustness of frozen VLA policies to camera perturbations. Future work will focus on robot experiments in real-world settings.

% These findings support active camera control as an effective way to recover the performance of frozen VLA policies under changing camera conditions. We leave robot experiments in real-world settings and extensions to other camera settings, such as exposure, color adjustment, and focus, for future work.

\clearpage
\section*{LLM Usage Statement}
We used ChatGPT (OpenAI) and Claude (Anthropic) in this work. The tools wrote much of the implementation and experiment code, and helped run the experiments and analyze their results; the authors directed this work and reviewed the code and outputs. For the manuscript, the tools were used to edit and refine text written by the authors, to help search for related work, and to give reviewer-style feedback on drafts. We also used them to discuss and refine ideas and claims that the authors proposed. The figures were prepared by the authors without generative AI. The authors take full responsibility for the content of this paper.

%% file: sec/X_suppl.tex
\clearpage
\maketitlesupplementary
\appendix

% figure 4 여러 모델 버전 supp에 추가

\section{Implementation Details}
\label{sec:supp_impl}

\noindent\textbf{Training Data Collection.\quad}
For each policy and suite, we collect clean rollouts from eight canonical initial states per task without filtering by task success. At up to 14 selected observation steps per rollout, we capture one reference view and six perturbed views of the same simulator state. For each random view, rotation is applied with probability $0.7$, with pan and tilt independently sampled within $\pm20^\circ$. Independently, focal length perturbation is applied with probability $0.8$, with multipliers sampled log-uniformly from $[0.67,2.0]$. The camera center remains fixed. We cache frozen policy features after standard evaluation preprocessing, without image augmentation.

\noindent\textbf{Training Configuration.\quad}
We train the keypoint heads and scale MLP using AdamW for 60 epochs with a batch size of 64. Their learning rates are $10^{-3}$ and $3\times10^{-4}$, with weight decay of $10^{-4}$ and $10^{-2}$, respectively. We use constant learning rates and identical training settings across policies and suites. After an initial six-state training and two-state validation split per task, we reinitialize the modules and retrain on all eight states for 60 epochs, using the final checkpoint for evaluation. After final head training, we fit the per-keypoint sigmoids using three additional initial states per task, disjoint from head training and controller development.

\noindent\textbf{Controller Configuration.\quad}
We set the keypoint score threshold $\tau=0.70$, fit acceptance threshold $\gamma=15$ pixels, convergence threshold $\eta=5$ pixels, and angular hold threshold $\epsilon=0.5^\circ$. Pixel thresholds use $224\times224$ policy-input coordinates. PreAlign uses up to $N=3$ rounds. We clip pan and tilt commands to $\pm20^\circ$ and the initial focal length correction factor to $[0.67,2.0]$. ChunkAlign uses the current policy query to compute camera updates for the next chunk's observation.

\noindent\textbf{Policy and Rendering Configuration.\quad}
We render external and wrist images at $256\times256$ using MuJoCo EGL and apply each policy's official evaluation preprocessing for $224\times224$ inputs. Zoom is implemented by changing the camera field of view. OpenVLA-OFT~\cite{kim2025oft}, \pihalf~\cite{black2025pi05}, and X-VLA~\cite{zheng2025xvla} execute 8, 8, and 30 actions per policy query, respectively. Maximum episode lengths are 220, 280, 300, and 520 steps for Spatial, Object, Goal, and Long, excluding 10 initial settling steps. Inference uses an NVIDIA RTX A6000 GPU.

\noindent\textbf{Evaluation Seeds.\quad}
Under combined rotation and focal length perturbations (Main \cref{tab:main_results,tab:exp2_timing,tab:exp3_actuation}), results for \ours, PreAlign, and ChunkAlign are averaged over three evaluation seeds (1234, 2026, and 3407). Each seed determines perturbation directions, environment randomness, and policy sampling noise, while initial states and perturbation magnitudes remain fixed. Baselines and all other results use seed 1234 unless otherwise specified.

\section{Preliminary Camera Objectives}
\label{sec:supp_preliminary}

\begin{figure*}[h]
  \centering
  \includegraphics[width=0.95\textwidth]{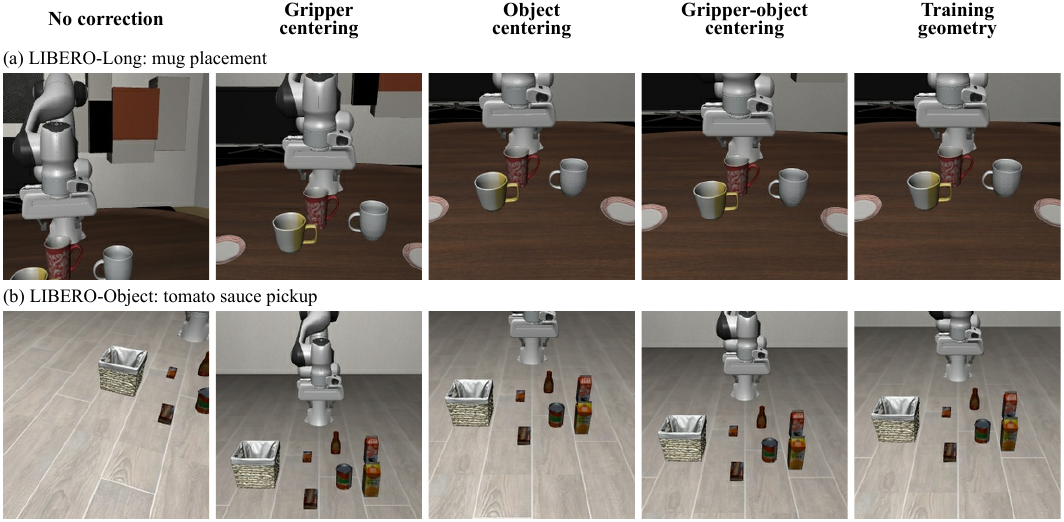}
  \vspace{-0.2cm}
  \caption{\textbf{Camera objectives of the preliminary study.} First policy input under the five conditions for (a) a LIBERO-Long task and (b) a LIBERO-Object task. Within each row, all conditions share the same initial state and camera perturbation.}
  \label{fig:supp_preliminary_objectives}
  \vspace{-2ex}
\end{figure*}

\cref{fig:supp_preliminary_objectives} shows the first policy input under each camera objective of Main \cref{sec:preliminary}. Gripper and object centering center the projected grasp point and the mean image projection of the task's target
objects, respectively. Gripper-object centering centers their image midpoint. 
% Object centering centers the mean image projection of the task's target objects, and gripper-object centering centers the midpoint between this point and the grasp point. 
Centering commands are not limited in range, so the target lies exactly at the image center after every update. The figure shows only the first input; the centering conditions keep rotating the camera before every action chunk as their targets move, whereas training geometry stays fixed. The illustrated cases follow the same protocol but are not among the 100 evaluated cases per suite.

\begin{table}[h]
  \centering
  \caption{\textbf{Computational overhead for a frozen policy.} Mean over 100 LIBERO-Object episodes under M perturbations. Memory: additional peak GPU allocation over no correction. Episode time for \ours is the sum of PreAlign and ChunkAlign.}
  \label{tab:supp_overhead}
  \footnotesize
  \setlength{\tabcolsep}{3.5pt}
  \begin{tabular}{llccc}
    \toprule
     & & Memory & Time/step & Time/episode \\
    Policy & Method & (MiB) & (ms) & (s) \\
    \midrule
    \multirow{4}{*}{OpenVLA-OFT} & AnyCamVLA~\cite{heo2026anycamvla} & 652.5 & 27.6 & 0.49 \\
     & \ours & 27.1 & -- & 0.29 \\
     & \quad -- PreAlign & -- & 117.1 & 0.24 \\
     & \quad -- ChunkAlign & -- & 7.4 & 0.05 \\
    \midrule
    \multirow{4}{*}{\pihalf} & AnyCamVLA~\cite{heo2026anycamvla} & 1077.9 & 29.2 & 0.52 \\
     & \ours & 15.2 & -- & 0.44 \\
     & \quad -- PreAlign & -- & 214.7 & 0.40 \\
     & \quad -- ChunkAlign & -- & 11.0 & 0.04 \\
    \midrule
    \multirow{4}{*}{X-VLA} & AnyCamVLA~\cite{heo2026anycamvla} & 917.0 & 27.7 & 0.19 \\
     & \ours & 2.0 & -- & 0.26 \\
     & \quad -- PreAlign & -- & 122.0 & 0.22 \\
     & \quad -- ChunkAlign & -- & 9.4 & 0.04 \\
    \bottomrule
  \end{tabular}
  \vspace{-2ex}
\end{table}

\section{Computational Overhead}
\label{sec:supp_overhead}

\cref{tab:supp_overhead} reports the computation that each method adds to a frozen policy. We measure 100 LIBERO-Object episodes per policy and method under the M perturbation, with identical initial states and perturbations across methods. OpenVLA-OFT, X-VLA, and the added components of both methods run on an NVIDIA RTX 4090 GPU, while the \pihalf policy runs on a separate RTX A6000 server. A step denotes one policy query for AnyCamVLA, one reacquired view for PreAlign, and one update for ChunkAlign.

AnyCamVLA synthesizes an image at every policy query. ChunkAlign adds 7.4--11.0\,ms per update without an additional policy forward pass and stops after convergence. PreAlign adds policy evaluations before manipulation: one policy forward pass takes 104, 198, and 108\,ms for OpenVLA-OFT, \pihalf, and X-VLA, respectively, so each reacquired view takes 117.1--214.7\,ms. In total, \ours adds 0.26--0.44\,s per episode, comparable to the 0.19--0.52\,s of AnyCamVLA. In these episodes, \ours matches the success rate of AnyCamVLA for OpenVLA-OFT and \pihalf (99\% for both methods) and exceeds it for X-VLA (90\% against 70\%), consistent with Main \cref{tab:main_results}. The added peak GPU memory is 2.0--27.1\,MiB for \ours, compared with 652.5--1077.9\,MiB for AnyCamVLA.

% AnyCamVLA synthesizes a view at every policy query, which takes 27.6--29.2\,ms. A ChunkAlign update evaluates the prediction heads and the reprojection fit in 7.4--11.0\,ms without an additional policy forward pass, and is no longer performed once the camera converges. Since ChunkAlign performs at most one update per policy query, running it alone adds less than 40\% of the time of AnyCamVLA. PreAlign is more expensive: each reacquired view requires one additional policy forward pass and takes 117.1--214.7\,ms, which amounts to 0.22--0.40\,s before the first action. With both stages, \ours adds 0.26--0.44\,s per episode, comparable to the 0.19--0.52\,s of AnyCamVLA. In memory, both configurations use the same prediction heads and add 2.0--27.1\,MiB, whereas the view synthesis model of AnyCamVLA adds 652.5--1077.9\,MiB. ChunkAlign alone is therefore the cheapest option in both time and memory, while PreAlign trades additional time before execution for the higher success rates in Main \cref{tab:exp2_timing}.

\section{Details of VLA Robustness to Perturbations}
\label{sec:suppo_robust}

\cref{tab:supp_detailed_results} extends Main \cref{tab:main_results}, with Homography using ground-truth camera parameters across all policies, suites, and perturbation levels. Digital correction is competitive under small perturbations, while \ours achieves higher average success under large perturbations for all three policies. For X-VLA under L perturbations, \ours achieves 91.2\%, compared with 49.6\% for Homography and 53.8\% for AnyCamVLA.

% provides the complete comparison corresponding to Main \cref{tab:main_results}, additionally including Homography with ground-truth camera parameters. Results cover all three policies, four LIBERO suites, and S/M/L perturbation levels. With small perturbations, digital correction using ground-truth camera parameters achieves competitive performance and sometimes outperforms \ours. As perturbations increase, its performance generally degrades more sharply, while \ours maintains high success rates. These results highlight the increasing benefit of physical camera control under larger viewpoint deviations, even without ground-truth test camera parameters.

\begin{table*}[t]
  \centering
  \caption{\textbf{Complete comparison for Main \cref{tab:main_results}, including Homography (GT).} Entries are success rates (\%). S/M/L denote perturbation magnitudes. All averages the four suites at each level, and Avg averages the three levels of All. GT denotes ground-truth camera parameters. Best results within each policy and column are bold.}
  \label{tab:supp_detailed_results}
  \begingroup
  \scriptsize
  \setlength{\tabcolsep}{2.8pt}
  \renewcommand{\arraystretch}{1.12}
  \resizebox{\textwidth}{!}{%
  \begin{tabular}{@{}ll*{15}{r}r@{}}
    \toprule
    \multirow{2}{*}{Policy} & \multirow{2}{*}{Method} & \multicolumn{3}{c}{Spatial} & \multicolumn{3}{c}{Object} & \multicolumn{3}{c}{Goal} & \multicolumn{3}{c}{Long} & \multicolumn{3}{c}{All} & \multirow{2}{*}{Avg} \\
    \cmidrule(lr){3-5}\cmidrule(lr){6-8}\cmidrule(lr){9-11}\cmidrule(lr){12-14}\cmidrule(lr){15-17}
    & & S & M & L & S & M & L & S & M & L & S & M & L & S & M & L & \\
    \midrule
    \multirow{5}{*}{OpenVLA-OFT} & No correction & 97.4 & 95.2 & 89.8 & 91.8 & 50.2 & 15.0 & 95.4 & 88.0 & 77.2 & 81.2 & 48.4 & 15.6 & 91.5 & 70.5 & 49.4 & 70.4 \\
     & Random & 96.2 & 94.2 & 89.4 & 74.8 & 45.8 & 12.2 & 94.2 & 86.8 & 76.4 & 63.6 & 44.4 & 13.8 & 82.2 & 67.8 & 48.0 & 66.0 \\
     & AnyCamVLA (GT) & \textbf{99.0} & 98.4 & 93.4 & \textbf{98.2} & 97.0 & 90.6 & 96.8 & 96.2 & 89.8 & 91.4 & 86.8 & 73.4 & 96.3 & 94.6 & 86.8 & 92.6 \\
     & Homography (GT) & 97.6 & 95.8 & 91.4 & 98.0 & 70.0 & 42.8 & 97.2 & 95.0 & 86.0 & 92.6 & 80.0 & 47.2 & 96.3 & 85.2 & 66.8 & 82.8 \\
     & ViewLA & 98.1 & \textbf{98.5} & \textbf{98.3} & 97.8 & \textbf{97.3} & \textbf{93.1} & \textbf{97.3} & \textbf{96.7} & \textbf{96.9} & \textbf{93.9} & \textbf{90.7} & \textbf{84.7} & \textbf{96.8} & \textbf{95.8} & \textbf{93.2} & \textbf{95.3} \\
    \midrule
    \multirow{5}{*}{$\pi_{0.5}$} & No correction & 98.0 & 98.2 & 85.8 & 98.6 & 94.4 & 89.6 & 96.4 & 93.4 & 81.2 & 89.6 & 77.6 & 54.0 & 95.7 & 90.9 & 77.7 & 88.1 \\
     & Random & 98.0 & 97.0 & 83.0 & 97.4 & 93.6 & 83.2 & 96.2 & 90.4 & 79.6 & 84.4 & 73.4 & 53.6 & 94.0 & 88.6 & 74.8 & 85.8 \\
     & AnyCamVLA (GT) & 98.6 & \textbf{99.4} & 94.2 & \textbf{99.2} & 98.2 & \textbf{98.6} & 97.6 & 97.2 & 94.0 & 90.8 & 91.2 & 81.4 & 96.5 & 96.5 & 92.0 & 95.0 \\
     & Homography (GT) & 98.4 & 94.2 & 80.2 & \textbf{99.2} & 97.8 & 92.4 & 98.2 & 96.4 & 89.2 & \textbf{92.2} & 82.4 & 58.4 & \textbf{97.0} & 92.7 & 80.0 & 89.9 \\
     & ViewLA & \textbf{98.9} & 98.6 & \textbf{97.9} & 98.8 & \textbf{98.5} & 96.9 & \textbf{98.3} & \textbf{97.6} & \textbf{97.8} & 91.7 & \textbf{91.6} & \textbf{87.9} & 96.9 & \textbf{96.6} & \textbf{95.1} & \textbf{96.2} \\
    \midrule
    \multirow{5}{*}{X-VLA} & No correction & 46.0 & 9.6 & 3.8 & 33.2 & 21.4 & 4.2 & 62.6 & 33.4 & 3.4 & 35.0 & 6.2 & 1.4 & 44.2 & 17.6 & 3.2 & 21.7 \\
     & Random & 35.8 & 13.4 & 1.4 & 37.2 & 19.8 & 4.6 & 49.4 & 26.4 & 5.6 & 27.8 & 9.6 & 1.2 & 37.5 & 17.3 & 3.2 & 19.3 \\
     & AnyCamVLA (GT) & 92.8 & 82.6 & 41.2 & 79.2 & 67.2 & 47.6 & \textbf{98.8} & 93.4 & 77.8 & 74.6 & 67.0 & 48.4 & 86.3 & 77.5 & 53.8 & 72.6 \\
     & Homography (GT) & \textbf{98.2} & 78.6 & 48.0 & \textbf{98.2} & 83.8 & 50.6 & 98.6 & 92.2 & 61.0 & \textbf{89.6} & 70.6 & 39.0 & \textbf{96.2} & 81.3 & 49.6 & 75.7 \\
     & ViewLA & 97.1 & \textbf{96.5} & \textbf{96.3} & 92.3 & \textbf{91.5} & \textbf{92.1} & 98.5 & \textbf{97.5} & \textbf{96.5} & 88.7 & \textbf{84.3} & \textbf{79.9} & 94.2 & \textbf{92.5} & \textbf{91.2} & \textbf{92.6} \\
    \bottomrule
  \end{tabular}%
  }
  \endgroup
  \vspace{-2ex}
\end{table*}

\section{Camera Alignment Accuracy}
\label{sec:suppo_geometric}

We quantify camera alignment under the combined rotation and focal-length perturbations evaluated in the main paper. For each policy and severity level, we aggregate 2,000 episodes across the four LIBERO suites and report the median and 90th percentile.

\noindent\textbf{Metrics.\quad}
\cref{tab:supp_alignment_accuracy} reports residual angular and focal scale errors and keypoint alignment RMS after PreAlign, with RMS also measured before correction and at episode termination. We compute RMS between ground truth keypoint projections under the actual and training cameras:

\begin{equation}
E_t^{\mathrm{img}}
=
\sqrt{\frac{1}{4}\sum_{k=1}^{4}
\left\|
\mathcal{P}_t(\mathbf{X}_{tk})
-
\mathcal{P}_0(\mathbf{X}_{tk})
\right\|_2^2}.
\end{equation}
Here, $\mathcal{P}_t$ and $\mathcal{P}_0$ project the current 3D keypoints through the actual and training cameras, respectively, including the corresponding policy's image preprocessing. All projections are expressed in the $224\times224$ policy-input frame. For S/M/L, the initial pan and tilt perturbation amplitudes are $5^\circ/10^\circ/20^\circ$, and the initial focal-scale errors are $10/25/50\%$. OpenVLA-OFT's 90\% crop produces approximately 5\% larger initial pixel RMS values for the same camera geometry. Zoom is set during initialization and remains fixed during subsequent execution, so the focal-scale error is unchanged after PreAlign.

\noindent\textbf{Results.\quad}
As shown in \cref{tab:supp_alignment_accuracy}, PreAlign reduces median keypoint RMS from 27.0--91.2 pixels to 3.1--5.8 pixels, with median angular residuals below $1.2^\circ$ across all settings. Under large perturbations, focal scale errors remain higher for OpenVLA-OFT and $\pi_{0.5}$ than for X-VLA and are not refined during execution because zoom stays fixed. RMS values after PreAlign and at episode termination also reflect different robot configurations, so their differences should not be attributed solely to camera correction.

\begin{table}[h]
\centering
\caption{\textbf{Camera alignment accuracy.}
Entries are median [90th percentile] over 2,000 episodes per policy and severity level.}
\label{tab:supp_alignment_accuracy}
\footnotesize
\setlength{\tabcolsep}{1.5pt}
\renewcommand{\arraystretch}{1.5}
\begin{tabular}{@{}ccccccc@{}}
\toprule
& \multirow{2}{*}{Level}
& \multicolumn{2}{c}{After PreAlign}
& \multicolumn{3}{c}{Keypoint RMS (px)} \\
\cmidrule(lr){3-4}\cmidrule(lr){5-7}
& & Angle ($^\circ$) & Focal (\%) & Initial & PreAlign & End \\
\midrule
\multirow{3}{*}{\rotatebox[origin=c]{90}{\shortstack{OpenVLA-\\OFT}}}
& S & 0.85 [1.90] & 4.0 [9.9]   & 28.5 [37.4]  & 3.8 [7.8]  & 3.7 [8.0] \\
& M & 0.91 [2.30] & 4.5 [12.1]  & 49.9 [68.2]  & 3.9 [8.5]  & 3.9 [8.3] \\
& L & 1.19 [3.63] & 13.0 [36.2] & 91.2 [115.9] & 5.8 [20.4] & 4.6 [14.5] \\
\midrule
\multirow{3}{*}{\rotatebox[origin=c]{90}{$\pi_{0.5}$}}
& S & 0.77 [1.76] & 4.0 [11.1]  & 27.0 [35.5]  & 3.1 [6.0]  & 2.7 [6.3] \\
& M & 0.93 [2.22] & 5.1 [14.1]  & 47.3 [64.7]  & 3.3 [6.4]  & 2.9 [6.9] \\
& L & 1.15 [3.23] & 16.7 [34.7] & 86.5 [110.0] & 5.4 [18.0] & 4.1 [16.1] \\
\midrule
\multirow{3}{*}{\rotatebox[origin=c]{90}{X-VLA}}
& S & 0.82 [1.43] & 2.7 [7.0]  & 27.0 [35.5]  & 3.9 [6.9] & 5.3 [9.7] \\
& M & 0.94 [1.76] & 3.6 [8.4]  & 47.3 [64.7]  & 4.0 [7.5] & 5.3 [10.2] \\
& L & 0.80 [2.28] & 4.5 [12.6] & 86.5 [110.0] & 4.3 [9.2] & 4.4 [9.1] \\
\bottomrule
\end{tabular}
\vspace{-2ex}
\end{table}

\begin{figure}[h]
  \centering
  \includegraphics[width=\columnwidth]{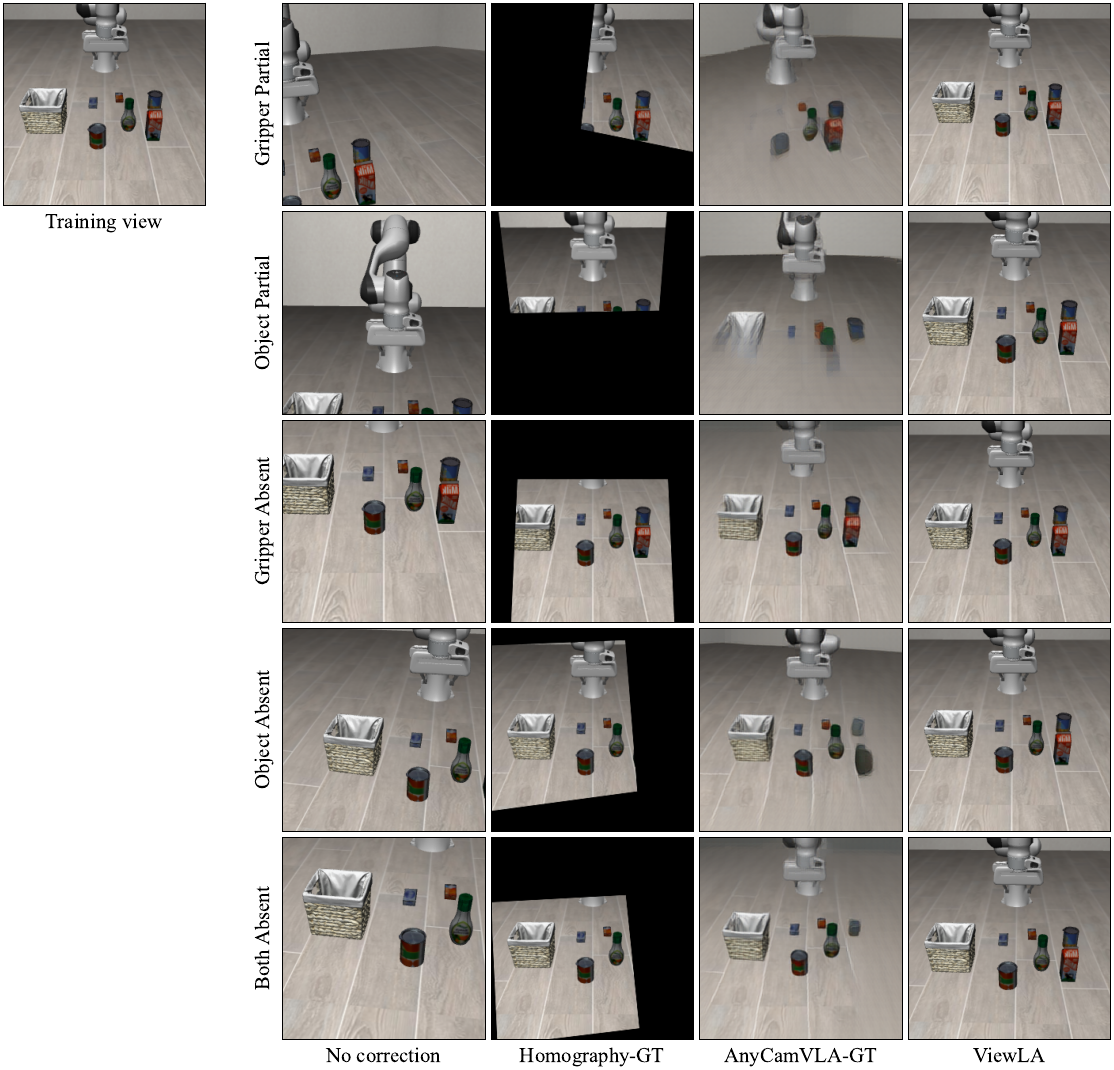}
  \vspace{-0.7cm}
  \caption{\textbf{Qualitative comparison under initial visibility loss.} Even with GT camera parameters, digital correction leaves missing or distorted content, while \ours physically reacquires the gripper and object.}
  \label{fig:supple_physical}
  \vspace{-2ex}
\end{figure}

\begin{figure*}[t]
    \centering
    \includegraphics[width=\textwidth]{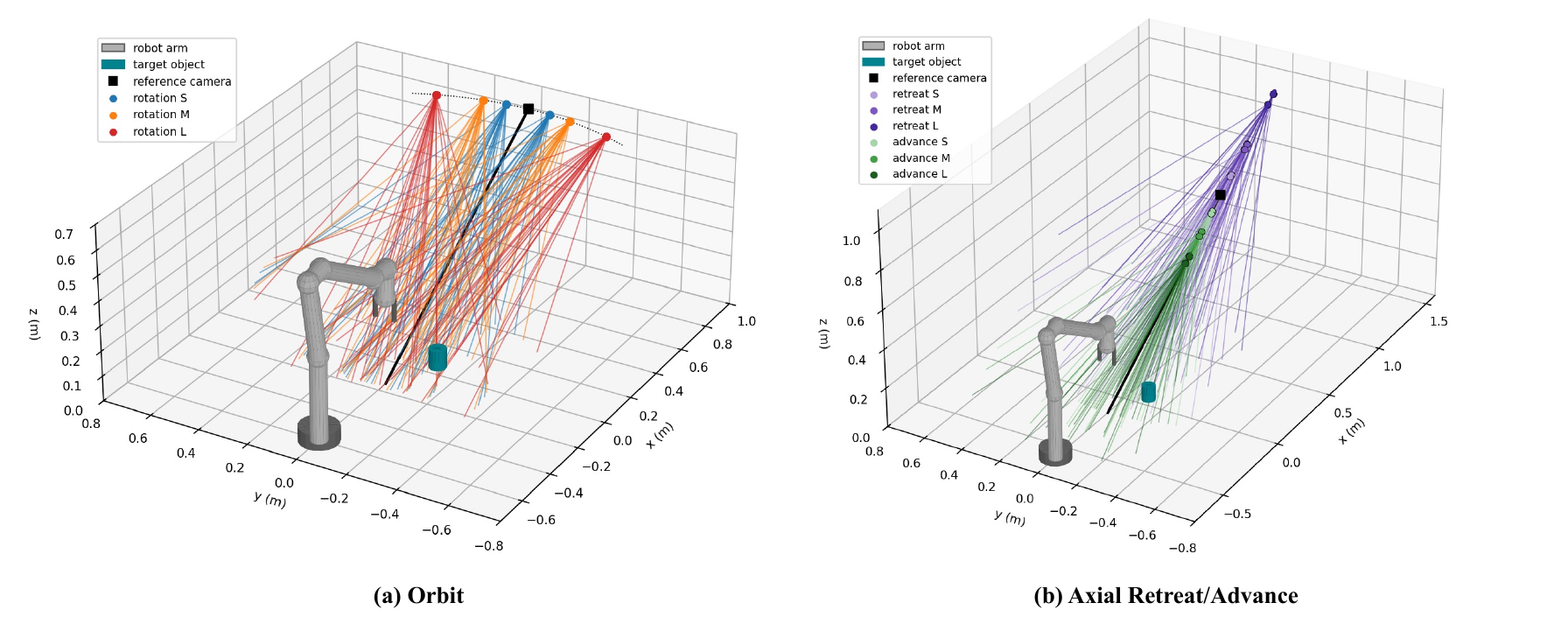}
    \vspace{-0.7cm}
    \caption{\textbf{Camera configurations under joint position and angular perturbations.} (a) Orbital and (b) axial displacements, each combined with S/M/L pan and tilt perturbations. Black squares mark the reference camera, and the cross in (a) marks the orbit pivot. Colored lines show the perturbed optical axes.}
    \label{fig:supp_position_setup}
    \vspace{-2ex}
\end{figure*}

\section{Evaluation under Initial Visibility Loss}
\label{sec:supp_digiphysi}

\noindent\textbf{Evaluation protocol.\quad}
For each condition in Main \cref{tab:exp4_visibility}, we start from 50 initial states per task across 10 LIBERO-Object tasks. We search over pan, tilt, and focal length, verifying candidate configurations using MuJoCo segmentation.
If no configuration satisfying the visibility criteria is found, the case is excluded, so a condition may contain fewer than 500 cases. Selection uses only visibility, without policy outcomes. All policies and methods share the same selected initial states and camera configurations.

\noindent\textbf{Qualitative results.\quad}
\cref{fig:supple_physical} illustrates the five initial visibility conditions. Even with ground-truth camera parameters, Homography leaves regions outside the captured image empty, while AnyCamVLA can misplace the gripper and object or distort their appearance. Physical reacquisition with \ours brings the missing content back into view.

\section{Performance under Camera Displacements}
\label{sec:supp_position}

\noindent\textbf{Evaluation setup.\quad}
We evaluate OpenVLA-OFT~\cite{kim2025oft}, \pihalf~\cite{black2025pi05}, and X-VLA~\cite{zheng2025xvla} on all 500 canonical initial states of LIBERO-Object (50 per task) without filtering. For A(Esti.), camera parameters are estimated by \ours assuming the reference camera position despite the displacement.

% using 50 initial states for each of its 10 tasks. All 500 states are evaluated without filtering. The reference camera is the external camera used during policy training.

\noindent\textbf{Camera perturbations.\quad}
Fig.~\ref{fig:supp_position_setup} illustrates the camera configurations. Orbital displacements rotate the camera center and
orientation together about the vertical axis through the intersection of the reference optical axis with the table plane. Axial displacements translate the camera along that optical axis. For each initial state, fixed seeds determine the orbit sign and one of eight pan and tilt directions. Horizontal and vertical directions perturb one axis,
while diagonals perturb both. The nine displacements combined with three angular levels yield 13,500 episodes per policy and method.

\noindent\textbf{Quantitative results.\quad}
Tab.~\ref{tab:supp_position_detailed} reports success rates for individual angular perturbation levels at each displaced camera position. Under L angular perturbations, \ours maintains success rates of at least 75.2\% and 93.6\% for OpenVLA-OFT and \pihalf, respectively, across all nine positions. X-VLA also benefits under axial shifts: at $+1.10d_{\mathrm{ref}}$ retreat with L angular perturbations, \ours achieves 94.6\% success, compared with 36.6\% for AnyCamVLA GT and 0.0\% without correction. Recovery remains limited under large camera displacements, particularly for X-VLA under orbital shifts.

\begin{figure*}[t]
  \centering
  \includegraphics[width=\textwidth]{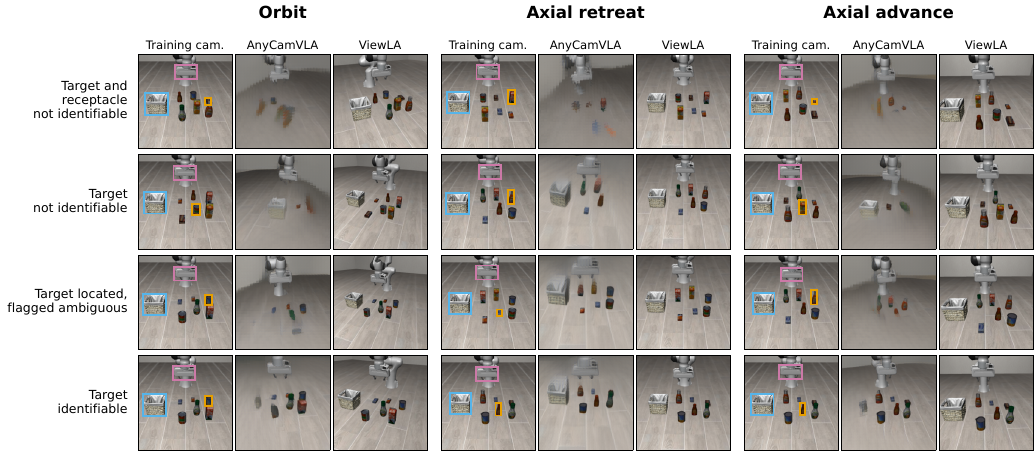}
  \vspace{-0.7cm}
  \caption{\textbf{Selected examples of the human reading.} Each triplet shows the training view (target: orange; receptacle: blue; gripper: pink) and the first external inputs to $\pi_{0.5}$ from AnyCamVLA (GT) and \ours for the same case. Row labels apply only to AnyCamVLA inputs. All episodes are successful.}
  \label{fig:supp_human_reading_examples}
  \vspace{-2ex}
\end{figure*}

\noindent\textbf{Hybrid of Physical PreAlign and AnyCamVLA View Synthesis.\quad}
V+A first applies PreAlign, then uses camera estimates from \ours at each action chunk for AnyCamVLA view synthesis. As shown in \cref{tab:supp_position_detailed}, this hybrid improves X-VLA performance in most axial-shift settings compared with \ours alone. For example, at $1.25d_{\mathrm{ref}}$ retreat under S angular perturbations, success increases from 87.0\% to 92.6\%. These results suggest that physical reacquisition and digital correction can be complementary under camera position changes.

\noindent\textbf{Initial Input Recognizability and Task Success.\quad}
We examine whether entities are identifiable in the first external input despite eventual task success. We analyze \pihalf with AnyCamVLA using ground truth camera parameters under the largest orbital, retreat, and advance displacements, each combined with L angular perturbations (\cref{tab:supp_position_detailed}). Each condition contains 500 episodes. Without using task outcomes, we sample 10 episodes per task from each condition, yielding 300 inputs in total.

Each input is annotated with reference to the training camera image from the same simulator state. Task outcomes are hidden during annotation. An entity is considered identifiable if both its identity and location can be discerned, even when partially visible or displaced from its reference position. Identifiable entities are clicked and may additionally be flagged as ambiguous; all others are marked as not identifiable.

Among the 287 successful episodes, the target and receptacle are not identifiable in 65.9\% and 57.5\% of initial inputs, respectively (\cref{tab:supp_human_reading}). Counting ambiguous cases as not identifiable raises these rates to 89.2\% and 89.5\%. \cref{fig:supp_human_reading_examples} shows examples across displacement types.

Repeat annotations of 40 inputs yield agreement rates of 85.0\%, 90.0\%, and 92.5\% for the target, receptacle, and gripper, respectively. This analysis uses a single annotator and covers only the first external image for one policy and method. Wrist images and subsequent observations remain available, so these results do not establish success without visual evidence.

\begin{table}[t]
\centering
\caption{\textbf{Human reading of the first external input of AnyCamVLA (GT) for $\pi_{0.5}$.} Left: successful episodes (287 in total) in which the entity is not identifiable. Right: task success rate (\%) by whether the entity is identifiable.}
\label{tab:supp_human_reading}
\small
\setlength{\tabcolsep}{5pt}
\renewcommand{\arraystretch}{1.12}
\begin{tabular}{@{}lcccc@{}}
\toprule
& \multicolumn{2}{c}{Not identifiable} & \multicolumn{2}{c}{Success rate (\%)} \\
\cmidrule(lr){2-3}\cmidrule(l){4-5}
Entity & Episodes & \% & Not identifiable & Identifiable \\
\midrule
Target     & 189 & 65.9 & 95.0 & 97.0 \\
Receptacle & 165 & 57.5 & 97.6 & 93.1 \\
Gripper    &  48 & 16.7 & 96.0 & 95.6 \\
\bottomrule
\end{tabular}
\vspace{-2ex}
\end{table}

\section{Details of Reusing Frozen VLA Features}
\label{sec:supp_frozenvla}

\noindent\textbf{Comparison setup.\quad}
As described in the main paper, \ours reuses visual features already computed by the frozen VLA, avoiding an additional visual backbone for camera estimation. We examine this design by comparing the reused features with features from separate frozen ResNet-18~\cite{he2016resnet} and DINOv2-B~\cite{oquab2023dinov2} encoders. Only the linear keypoint heads and scale MLP are trained.

To reduce differences in spatial feature resolution, we compare encoders with approximately matched feature grids. For OpenVLA-OFT and $\pi_{0.5}$, we compare their $16\times16$ VLA features with $14\times14$ ResNet-18 and $16\times16$ DINOv2-B features. For X-VLA, we compare its $7\times7$ features with $7\times7$ ResNet-18 and $8\times8$ DINOv2-B features. For the ResNet-18 and DINOv2-B experiments, we train the keypoint heads and scale MLP using AdamW with a learning rate of $5\times10^{-4}$, a two-epoch warm-up, and cosine decay. The training settings for \ours are described in \cref{sec:supp_impl}. We evaluate all feature sources on LIBERO-Object under S/M/L perturbations.

For computational cost measurements, we run the same 100 LIBERO-Object episodes under the M perturbation for each policy and feature source. Processes run sequentially on a single NVIDIA RTX 3090 GPU hosting both the policy and prediction modules, excluding the first episode of each process as warm-up. ResNet-18 and DINOv2-B use $14\times14$ and $16\times16$ grids, respectively, for all timing measurements, differing from the X-VLA success-rate comparison in \cref{tab:supp_feature_backbones}.

\noindent\textbf{Results and discussion.\quad}
\cref{tab:supp_feature_backbones} shows that frozen DINOv2-B exceeds reused VLA
features by 0.9--3.6 pp in average success across the three policies, while ResNet-18 also provides competitive results. Separate frozen encoders also support effective camera control, while VLA feature reuse avoids an additional visual backbone.

% \noindent\textbf{Results and discussion.\quad}
% \cref{tab:supp_feature_backbones} reports success rates under S/M/L perturbations. Frozen DINOv2-B achieves average success rates of 96.9\%, 98.7\%, and 94.7\% for OpenVLA-OFT, $\pi_{0.5}$, and X-VLA, respectively, compared with 95.9\%, 97.8\%, and 91.1\% for \ours. ResNet-18 also provides competitive results, although its performance relative to reused VLA features varies across policies.

% These results show that separate frozen encoders are viable feature sources for camera control and can improve task success. The practical benefit of feature reuse is effective camera control without an additional visual backbone. In particular, ChunkAlign uses features from the same forward pass that predicts the current action chunk, whereas separate encoders require an additional visual encoding step for camera estimation.

\noindent\textbf{Computational cost.\quad}
\cref{tab:supp_feature_cost} compares prediction cost and first-action latency. Reused VLA features require 1.4--4.7 ms per prediction, compared with 8.7--14.7 ms for separate encoders, including visual encoding. Separate encoders reach the first action in 0.58--0.68 s, compared with 0.91--1.13 s for \ours, because they process reacquired PreAlign views without policy forward passes and query the policy only for the selected view. Feature reuse therefore reduces prediction cost during ChunkAlign, while separate encoders reduce startup latency.

% \noindent\textbf{Computational cost.\quad}
% \cref{tab:supp_feature_cost} compares prediction cost and time to the first action. The prediction modules of \ours contain 0.27--1.07M parameters and take 1.4--4.7\,ms per observation. During ChunkAlign, they reuse features from the same forward pass that predicts the current action chunk. Separate ResNet-18 and DINOv2-B backbones contain 11.3M and 86.8M parameters, respectively, and their prediction pipelines take 8.7--9.4\,ms and 13.3--14.7\,ms per observation, including visual encoding.

% Separate encoders reach the first action in 0.58--0.68\,s, compared with 0.91--1.13\,s for \ours. They evaluate reacquired PreAlign views without a policy forward pass and query the policy once for the selected view. In comparison, \ours performs 2.8--3.0 policy forward passes before the first action. Feature reuse therefore reduces added parameters and prediction overhead during ChunkAlign, while a separate encoder reduces the policy evaluations required by PreAlign and reaches the first action sooner.

\begin{table*}[t]
\centering
\setlength{\tabcolsep}{3pt}
\caption{\textbf{Success rate (\%) under joint camera position and angular perturbations on LIBERO-Object.}
S/M/L denote per-axis pan and tilt amplitudes of $5^\circ/10^\circ/20^\circ$.
None denotes no correction.
\textbf{V}: \ours.
\textbf{A(GT)} and \textbf{A(Esti.)} use AnyCamVLA with ground truth camera parameters and V's first accepted camera estimate, respectively, while keeping the external camera fixed.
V+A combines \ours{} with AnyCamVLA.
Axial percentages are relative to the initial camera--target distance $d_{\mathrm{ref}}$.
For each policy and row, the highest and second-highest distinct values are \textbf{bold} and \underline{underlined}, respectively, including ties.}
\label{tab:supp_position_detailed}
\resizebox{\textwidth}{!}{%
\begin{tabular}{llc*{5}{c}|*{5}{c}|*{5}{c}}
\toprule
\multicolumn{1}{c}{%
  \multirow{2}{*}[-3pt]{\shortstack{Position\\change}}%
}
& \multicolumn{1}{c}{%
  \multirow{2}{*}[-3pt]{\shortstack{Displace-\\ment}}%
}
& \multirow{2}{*}[-3pt]{\shortstack{Angular\\level}}
& \multicolumn{5}{c|}{OpenVLA-OFT~\cite{kim2025oft}}
& \multicolumn{5}{c|}{$\pi_{0.5}$~\cite{black2025pi05}}
& \multicolumn{5}{c}{X-VLA~\cite{zheng2025xvla}} \\
\cmidrule(lr){4-8}
\cmidrule(lr){9-13}
\cmidrule(lr){14-18}
& & & None & A(GT) & A(Esti.) & V+A & V
    & None & A(GT) & A(Esti.) & V+A & V
    & None & A(GT) & A(Esti.) & V+A & V \\
\midrule

\multirow{9}{*}{Orbit}
& \multirow{3}{*}{$5^\circ$}
& S
& 88.6 & \textbf{97.0} & 95.6 & 96.6 & \underline{96.8}
& \underline{99.0} & 98.2 & 98.2 & 98.6 & \textbf{99.2}
& 21.2 & 76.6 & 73.8 & \textbf{83.4} & \underline{82.0} \\
& & M
& 39.8 & \underline{96.0} & 86.6 & \underline{96.0} & \textbf{96.2}
& 94.8 & 98.0 & 97.8 & \textbf{98.8} & \underline{98.4}
& 14.8 & 60.8 & 46.8 & \textbf{83.8} & \underline{80.4} \\
& & L
& 12.4 & 70.0 & 44.6 & \underline{92.0} & \textbf{95.4}
& 79.6 & 95.4 & 93.2 & \underline{98.2} & \textbf{98.6}
& 1.0 & 31.6 & 17.0 & \textbf{84.8} & \underline{83.0} \\
\cmidrule(lr){2-18}
& \multirow{3}{*}{$10^\circ$}
& S
& 84.4 & 88.8 & 92.8 & \textbf{95.0} & \underline{94.0}
& 97.6 & \textbf{99.0} & \textbf{99.0} & \underline{98.2} & \underline{98.2}
& 28.2 & \textbf{75.6} & 53.4 & \underline{66.4} & 61.6 \\
& & M
& 32.0 & \underline{90.0} & 83.4 & \textbf{94.2} & \textbf{94.2}
& 93.2 & 96.0 & 97.4 & \underline{98.0} & \textbf{98.2}
& 10.6 & 55.6 & 40.6 & \textbf{63.8} & \underline{63.4} \\
& & L
& 12.6 & 66.8 & 47.6 & \underline{88.0} & \textbf{89.8}
& 74.4 & 92.6 & 91.8 & \underline{98.2} & \textbf{98.6}
& 0.4 & 28.6 & 13.2 & \textbf{57.2} & \underline{56.0} \\
\cmidrule(lr){2-18}
& \multirow{3}{*}{$20^\circ$}
& S
& 69.0 & 74.4 & 87.8 & \textbf{94.0} & \underline{90.2}
& 96.0 & 97.0 & 96.8 & \textbf{97.8} & \underline{97.4}
& 17.2 & \textbf{67.8} & 30.6 & 33.0 & \underline{33.2} \\
& & M
& 22.0 & 74.2 & 71.6 & \underline{84.0} & \textbf{85.0}
& 87.6 & 90.6 & 95.2 & \textbf{98.0} & \underline{97.6}
& 10.4 & \textbf{46.4} & 19.0 & \underline{34.4} & 32.4 \\
& & L
& 7.8 & 61.2 & 40.2 & \underline{70.0} & \textbf{75.2}
& 66.0 & 90.8 & 90.2 & \textbf{97.8} & \underline{96.4}
& 0.0 & 23.0 & 10.6 & \underline{30.2} & \textbf{33.0} \\
\midrule

\multirow{9}{*}{Axial Retreat}
& \multirow{3}{*}{$1.10d_{\mathrm{ref}}$}
& S
& 91.0 & \underline{97.6} & 96.8 & \underline{97.6} & \textbf{98.8}
& 98.4 & \textbf{99.2} & \underline{98.8} & 98.6 & \underline{98.8}
& 31.8 & 75.0 & 82.2 & \textbf{94.4} & \underline{91.4} \\
& & M
& 41.6 & \underline{97.4} & 94.0 & 97.2 & \textbf{98.4}
& 96.2 & \textbf{98.8} & 97.8 & \underline{98.4} & 98.2
& 17.6 & 63.4 & 52.0 & \textbf{94.8} & \underline{92.6} \\
& & L
& 9.2 & 70.4 & 45.6 & \underline{93.0} & \textbf{95.2}
& 74.6 & 96.0 & 93.2 & \textbf{98.2} & \underline{97.6}
& 0.0 & 36.6 & 19.0 & \textbf{95.0} & \underline{94.6} \\
\cmidrule(lr){2-18}
& \multirow{3}{*}{$1.25d_{\mathrm{ref}}$}
& S
& 74.8 & \underline{97.4} & 97.0 & 96.6 & \textbf{98.2}
& 95.2 & 97.8 & \underline{98.4} & \textbf{99.2} & 98.2
& 31.0 & 77.2 & 83.4 & \textbf{92.6} & \underline{87.0} \\
& & M
& 37.6 & 96.2 & 93.2 & \underline{96.4} & \textbf{97.2}
& 90.8 & \textbf{99.6} & \underline{98.6} & 97.4 & 97.6
& 9.0 & 58.0 & 44.6 & \textbf{90.6} & \underline{86.4} \\
& & L
& 9.0 & 69.4 & 46.4 & \underline{94.2} & \textbf{94.4}
& 72.4 & 95.4 & 92.8 & \textbf{97.0} & \underline{96.4}
& 1.8 & 31.8 & 16.4 & \textbf{96.2} & \underline{95.6} \\
\cmidrule(lr){2-18}
& \multirow{3}{*}{$1.50d_{\mathrm{ref}}$}
& S
& 52.4 & \textbf{97.2} & \underline{95.6} & 91.6 & 93.6
& 89.2 & \textbf{99.4} & 98.0 & 97.8 & \underline{98.4}
& 21.2 & \textbf{78.4} & \underline{77.2} & 70.6 & 65.4 \\
& & M
& 32.0 & \textbf{96.6} & 87.6 & 90.6 & \underline{91.8}
& 88.6 & \textbf{98.2} & 96.8 & \underline{97.2} & \underline{97.2}
& 5.6 & 53.6 & 36.2 & \textbf{81.0} & \underline{75.8} \\
& & L
& 6.2 & 73.6 & 34.0 & \underline{79.6} & \textbf{81.6}
& 65.8 & \textbf{95.8} & 93.2 & \underline{93.8} & 93.6
& 0.4 & 29.6 & 16.2 & \textbf{80.0} & \underline{77.8} \\
\midrule

\multirow{9}{*}{Axial Advance}
& \multirow{3}{*}{$0.91d_{\mathrm{ref}}$}
& S
& 89.0 & \textbf{98.4} & 96.0 & \underline{97.2} & \underline{97.2}
& \textbf{99.2} & 98.2 & \underline{98.8} & 98.4 & 98.0
& 22.8 & 81.4 & 85.0 & \textbf{95.0} & \underline{94.2} \\
& & M
& 40.4 & 95.8 & 80.4 & \underline{97.0} & \textbf{97.8}
& 94.6 & 98.0 & 98.4 & \underline{98.6} & \textbf{99.2}
& 11.2 & 62.6 & 53.8 & \textbf{93.8} & \underline{92.4} \\
& & L
& 9.2 & 72.8 & 43.8 & \underline{92.2} & \textbf{93.2}
& 78.0 & 97.0 & 91.4 & \textbf{99.2} & \underline{99.0}
& 0.0 & \underline{31.8} & 20.0 & \textbf{94.4} & \textbf{94.4} \\
\cmidrule(lr){2-18}
& \multirow{3}{*}{$0.80d_{\mathrm{ref}}$}
& S
& 80.0 & \textbf{97.4} & 95.2 & \underline{96.0} & \underline{96.0}
& 98.0 & \underline{98.8} & \textbf{99.0} & 98.6 & \underline{98.8}
& 13.2 & \textbf{86.6} & \underline{85.6} & 85.2 & 84.0 \\
& & M
& 38.6 & \underline{92.8} & 75.8 & \textbf{96.4} & \textbf{96.4}
& 91.8 & \underline{99.4} & 98.0 & \textbf{99.6} & 98.6
& 5.2 & 59.2 & 53.0 & \underline{87.6} & \textbf{87.8} \\
& & L
& 11.0 & 72.6 & 41.0 & \textbf{89.4} & \underline{89.0}
& 84.6 & 97.4 & 94.4 & \underline{98.2} & \textbf{99.0}
& 0.4 & 37.0 & 18.8 & \textbf{90.2} & \underline{89.4} \\
\cmidrule(lr){2-18}
& \multirow{3}{*}{$0.67d_{\mathrm{ref}}$}
& S
& 59.0 & \textbf{96.6} & 80.8 & \underline{95.2} & 93.8
& 91.2 & \underline{98.8} & 97.6 & \underline{98.8} & \textbf{99.0}
& 1.0 & \textbf{88.0} & 72.2 & \underline{80.8} & \underline{80.8} \\
& & M
& 31.2 & 87.0 & 60.8 & \underline{92.0} & \textbf{92.8}
& 77.6 & \underline{98.8} & 96.4 & \underline{98.8} & \textbf{99.0}
& 0.0 & 68.6 & 47.6 & \textbf{73.6} & \underline{72.0} \\
& & L
& 12.6 & 67.2 & 39.6 & \underline{81.8} & \textbf{84.6}
& 78.6 & 96.2 & 92.4 & \underline{98.0} & \textbf{98.8}
& 0.2 & 39.0 & 15.0 & \textbf{85.6} & \underline{83.4} \\
\bottomrule
\end{tabular}%
}
\vspace{-2ex}
\end{table*}

\begin{table}[t]
\centering
\caption{\textbf{Frozen encoder comparison at approximately matched spatial resolutions.}
Entries are success rates (\%); Avg averages S/M/L.
Best results per policy and column are bold.}
\label{tab:supp_feature_backbones}

\setlength{\tabcolsep}{3pt}
\renewcommand{\arraystretch}{1.15}
\resizebox{\columnwidth}{!}{%
\begin{tabular}{@{}llccccc@{}}
\toprule
Policy & Frozen encoder & Grid & S & M & L & Avg \\
\midrule
\multirow{3}{*}{OpenVLA-OFT} & VLA (\ours) & $16\times16$ & \textbf{98.2} & \textbf{98.2} & 91.4 & 95.9 \\
& ResNet-18 & $14\times14$ & 96.4 & 96.8 & \textbf{97.0} & 96.7 \\
& DINOv2-B & $16\times16$ & 97.0 & 96.8 & 96.8 & \textbf{96.9} \\
\midrule
\multirow{3}{*}{$\pi_{0.5}$} & VLA (\ours) & $16\times16$ & 98.6 & 97.8 & 97.0 & 97.8 \\
& ResNet-18 & $14\times14$ & \textbf{99.0} & \textbf{99.2} & 97.6 & 98.6 \\
& DINOv2-B & $16\times16$ & 98.6 & 98.4 & \textbf{99.0} & \textbf{98.7} \\
\midrule
\multirow{3}{*}{X-VLA} & VLA (\ours) & $7\times7$ & 90.6 & 90.8 & 91.8 & 91.1 \\
& ResNet-18 & $7\times7$ & 91.4 & 90.4 & 88.0 & 89.9 \\
& DINOv2-B & $8\times8$ & \textbf{93.4} & \textbf{94.8} & \textbf{96.0} & \textbf{94.7} \\
\bottomrule
\end{tabular}%
\vspace{-2ex}
}
\end{table}

\begin{table}[t]
  \centering
  \caption{\textbf{Computational cost of feature reuse and separate encoders.} Params: added parameters. Prediction: prediction time per observation, including separate visual encoding. Policy fwd.: policy forward passes before the first action. First action: latency from the first observation to the first robot action.}
  \label{tab:supp_feature_cost}
  \footnotesize
  \setlength{\tabcolsep}{4pt}
  \renewcommand{\arraystretch}{1.1}
  \resizebox{\columnwidth}{!}{%
  \begin{tabular}{@{}llcccc@{}}
    \toprule
     & & Params & Prediction & Policy & First \\
    Policy & Encoder & (M) & (ms) & fwd. & action (s) \\
    \midrule
    \multirow{3}{*}{OpenVLA-OFT}
      & VLA (\ours) & 1.07 & 1.4  & 2.97 & 1.00 \\
      & ResNet-18   & 11.3 & 8.7  & 1.00 & 0.58 \\
      & DINOv2-B    & 86.8 & 13.3 & 1.00 & 0.65 \\
    \midrule
    \multirow{3}{*}{$\pi_{0.5}$}
      & VLA (\ours) & 0.53 & 4.7  & 2.90 & 1.13 \\
      & ResNet-18   & 11.3 & 9.4  & 1.00 & 0.68 \\
      & DINOv2-B    & 86.8 & 14.7 & 1.00 & 0.68 \\
    \midrule
    \multirow{3}{*}{X-VLA}
      & VLA (\ours) & 0.27 & 1.6  & 2.82 & 0.91 \\
      & ResNet-18   & 11.3 & 9.4  & 1.00 & 0.61 \\
      & DINOv2-B    & 86.8 & 13.5 & 1.00 & 0.60 \\
    \bottomrule
  \end{tabular}%
  \vspace{-2ex}
  }
\end{table}